\pdfoutput=1
\documentclass[10pt]{article} 
\usepackage[preprint]{tmlr} 

\usepackage{natbib}
\usepackage{url}
\usepackage{graphicx}
\usepackage{float}
\usepackage{booktabs}
\usepackage{amsmath,amssymb,amsthm}
\usepackage{hyperref} 

\newtheorem{proposition}{Proposition}
\newcommand{\KIt}{KI\textsuperscript{2}}
\newcommand{\KIe}{\mathrm{KI}^2_{\mathrm{edge}}}
\newcommand{\KIn}{\mathrm{KI}^2_{\mathrm{net}}}
\newcommand{\RMS}{\mathrm{RMS}}
\newcommand{\std}{\mathrm{std}}
\newcommand{\Nh}{\hat{N}}
\newcommand{\net}[1]{\textsf{#1}}

\title{\texorpdfstring{KI\textsuperscript{2}}{KI2}: Simulatability-Based Interpretability Indices for Kolmogorov--Arnold Networks}

\author{\name Walaa Amer\email walaaa@uci.edu \\
      \addr Center for Embedded \& Cyber-Physical Systems, University of California, Irvine \\
      \name Chaoran Yuan\email chaory2@uci.edu \\
      \addr Center for Embedded \& Cyber-Physical Systems, University of California, Irvine\\
      \name Jinfeng Shi\email jinfengs@uci.edu \\
      \addr Center for Embedded \& Cyber-Physical Systems, University of California, Irvine\\
      \name Fadi Kurdahi\email kurdahi@uci.edu \\
      \addr Center for Embedded \& Cyber-Physical Systems, University of California, Irvine}

\begin{document}

\maketitle

\begin{abstract}
Kolmogorov--Arnold Networks (KANs) learn a univariate function on every edge, a structure often cited as a source of interpretability, with trained KANs sometimes used to infer laws from scientific data. Interpretability, however, is not guaranteed by the architecture: training primarily optimizes predictive performance, and a network with individually plottable edges may still be difficult to simulate. Without a quantitative measure, claims of KAN interpretability are difficult to assess systematically, equally accurate networks are difficult to compare, and interpretations based on their edges lack a consistent evaluation criterion. We propose KI\textsuperscript{2}, a pair of deterministic indices that serve as structural proxies for simulatability, the extent to which a reader can follow a network's computation from input to output. Both score a whole pruned network, describing each of its edges by the most faithful familiar function. The edge-level index measures the quality of these edge descriptions regardless of how many there are: it multiplies their fidelity, measured at the network's output, by their separability, the share of edges that do not apply a curve to a mix of inputs. The network-level index adds the number of edges that must be evaluated. On networks trained on 40 target functions of known structure, the indices respond to unfamiliar edge functions and input interactions as intended and vary substantially among equally accurate networks, indicating that accuracy does not determine these simulatability-related properties. In an exploratory study, both indices predicted how accurately a language-model reader simulated network outputs (within-law Spearman $\rho \approx 0.43$) better than edge count, test error or function-level interpretability measures. We also present an extension of the indices to ReLU multilayer perceptrons.
\end{abstract}

\section{Introduction}

Kolmogorov--Arnold Networks (KANs) \citep{liu2025kan} are neural networks inspired by the Kolmogorov--Arnold representation theorem, in which every connection applies a learnable function of one variable and every unit sums its inputs. Because the network consists of compositions of univariate functions and additions, individual edge functions can be plotted, and KANs are therefore often described as interpretable. Learned edge functions can also be replaced by symbolic expressions to recover candidate laws from scientific data \citep{liu2024kan2}.

The theorem, however, establishes only the existence of a decomposition into univariate functions; it does not guarantee that the decomposition is readable: its inner functions are in general highly irregular \citep{girosi1989}. Training prioritizes prediction error, and networks with different edge functions can achieve comparable accuracy without necessarily favoring recognizable functional forms. Moreover, because nodes only add, input interactions arise when a nonlinear edge operates on a value combining multiple inputs, which cannot be interpreted one input at a time. How easily a trained KAN can be simulated is therefore likely to depend on its learned representation: whether its edges resemble known functions, how many must be evaluated, and how often they act on mixed inputs.

Current evaluation practices do not directly quantify these properties: edge plots are often assessed visually, while existing interpretability measures, including a recent KAN-specific index \citep{mbasso2026}, typically evaluate either the model's prediction function or an extracted formula rather than the network representation itself (Section~\ref{sec:related}). Consequently, claims about KAN interpretability remain difficult to evaluate consistently, and equally accurate networks cannot readily be compared on properties expected to affect their simulatability.

\citet{lipton2018} describes a model as \emph{simulatable} if a person can step through its computation from input to output in reasonable time; the ability to plot individual KAN edges makes their components inspectable, but does not necessarily make the full network simulatable. Human studies show that simulation degrades as models grow and as more inputs interact \citep{lage2019,poursabzi2021}, and operationalize simulatability by asking users to predict model behavior \citep{hase2020}. For a KAN, simulation reduces to evaluating univariate functions and adding the results. Although a spline may be difficult to evaluate manually, an approximation using a familiar function may be easier to follow. We therefore approximate simulatability through measurable quantities that we expect to affect it: the output error introduced when every edge is replaced by such an approximation, how many approximations must be evaluated, and how many act on mixtures of inputs, forcing a reader to carry combined values.

These quantities answer two questions: how readable the typical part of a network is, and how many parts there are. A network with a few strongly interacting edges and one with many separable edges may be difficult to simulate for different reasons. We therefore introduce \KIt{} as two deterministic indices in $[0,1]$. Both score a whole pruned network, describing each of its edges by the most faithful member of a small library of familiar functions. The \emph{edge-level} index measures the quality of these edge descriptions independently of their number: it combines their fidelity, measured at the output, with their separability, the share of edges that do not apply a curve to a mix of inputs. The \emph{network-level} index adds the number of edges. Both require only the trained network and a sample of its inputs, without relying on human annotations. Our contributions are:
\begin{itemize}
\item \textbf{Two indices that proxy simulatability} for trained KANs, with formal bounds, an explicit edge-count penalty, and invariance of the edge-level index to parallel edge replication (Section~\ref{sec:method}).
\item \textbf{An evaluation} on networks of one to four layers trained on 40 laws of known structure, including a worked example, a comparison with a variance-based KAN index, and an exploratory study in which a language model estimates network outputs from edge plots, with comparisons to simpler baselines (Section~\ref{sec:exp}).
\item \textbf{An exact extension} to multilayer perceptrons (Section~\ref{sec:mlp}).
\end{itemize}

\section{Background and Related Work}
\label{sec:related}

\paragraph{Kolmogorov--Arnold Networks.} The Kolmogorov--Arnold theorem states that every continuous $f:[0,1]^d\to\mathbb{R}$ can be written as
\begin{equation}
f(x) = \sum_{q=0}^{2d} \Phi_q\Big(\sum_{p=1}^{d} \psi_{q,p}(x_p)\Big)
\label{eq:ka}
\end{equation}
with continuous univariate functions $\Phi_q$ and $\psi_{q,p}$ \citep{kolmogorov1957}. A KAN \citep{liu2025kan} generalizes this two-layer representation into a trainable architecture with flexible width and depth. The architecture comprises layers of \emph{nodes}; an \emph{edge} connects node $i$ in one layer to node $j$ in the next and applies a learnable univariate function $\phi_{ij}$ to the value $z_i$ of node $i$, and node $j$ takes the value $z_j = b_j + \sum_i \phi_{ij}(z_i)$ with a learned bias $b_j$. Eq.~\eqref{eq:ka} is a KAN with $d$ inputs, $2d+1$ hidden nodes and one output. In the efficient-kan implementation \citep{efficientkan} that we use, an edge computes $\phi(u) = w_b\,\mathrm{silu}(u) + \sum_c w_c B_c(u)$, where $\mathrm{silu}(u) = u/(1+e^{-u})$ is a fixed base function, the $B_c$ are cubic B-spline basis functions and $w_b, w_c$ are learned weights. We write a hidden layout such as $[4,4]$ for two hidden layers of four nodes. Because nodes only add, a KAN can model an interaction between inputs only through a nonlinear edge on a value that depends on several inputs.

\paragraph{Quantitative interpretability measures.} Functionally grounded evaluation uses formal proxies in place of direct human-subject studies \citep{doshivelez2017}. Relevant proxies can be grouped into three families, each with limitations for distinguishing equally accurate KAN representations. \emph{Function-level} measures, such as the number of features, interaction strength and main-effect complexity of \citet{molnar2019} or the H-statistic \citep{friedman2008}, are computed from the prediction function alone and ignore model structure. Although applicable to KANs, these measures can assign similar scores to networks approximating the same function because they characterize the learned function rather than its internal representation. The closest prior index for KANs, by \citet{mbasso2026}, belongs to this family: it reports the share of output variance explained by one-variable main effects, estimated by projecting a trained network onto its own edge functions. It rewards additive functions regardless of how a network represents them, does not assess whether the edges are familiar functions or how many must be evaluated, and is supported by comparisons between model families rather than by a simulation task (Section~\ref{sec:variance} compares it with \KIt{} experimentally). \emph{Surrogate} measures score a simple model fitted to the network, such as the average decision path length of a tree \citep{wu2018}; for a KAN, this omits the edge functions that a reader would evaluate. \emph{Formula} measures from symbolic regression, such as expression size in AI Feynman \citep{udrescu2020} and PySR \citep{cranmer2023}, weighted complexity \citep{kommenda2015}, the order of nonlinearity \citep{vladislavleva2009} or a model of interpretability learned from a user survey \citep{virgolin2020}, characterize formula complexity without necessarily evaluating how faithfully the formula reproduces the original network \citep{jacovi2020}. Notably, \citet{virgolin2020} found nested non-arithmetic operations to hurt interpretability most, a property related to the input mixing captured by our separability term.

\paragraph{Symbolic descriptions of KANs.} Because every KAN edge is a function of one variable, a trained KAN can be converted into a formula edge by edge. \citet{liu2025kan} propose this as the main route to interpreting a KAN: after training with a sparsity penalty and pruning, each remaining edge is compared with the functions of a symbolic library, each wrapped as $c\,f(au+b)+d$ so that it can be shifted and scaled to match the edge; the affine parameters are fitted to the edge's samples, the best-fitting candidate is selected, optionally favoring simpler ones, and the edge is fixed to it. Once every edge is fixed, the network can be retrained to adjust the affine parameters, and composing the fixed edges along the network yields a closed-form expression. \citet{liu2024kan2} extend this workflow with multiplication nodes and with tools that compile known formulas into KANs and extract tree-like structure from trained ones. In both works, the result is evaluated by whether it recovers the formula that generated the data, which must therefore be known; how faithfully the expression reproduces the trained network, and how difficult it is to follow, are not themselves quantified. \KIt{} uses the same edge form and a smaller library, but treats the description as an object to be scored rather than a formula to be recovered: it keeps each edge's best fit without retraining, measures how faithfully the resulting description reproduces the network's output (fidelity), and locates input mixing in the network's structure (separability), without requiring a reference formula or a separate search for a global symbolic expression.

\section{The \texorpdfstring{KI\textsuperscript{2}}{KI2} Indices}
\label{sec:method}

The indices take a trained single-output KAN $N$ and a sample $X$ of inputs from the data distribution. For a function $g$ of the input, $\RMS_X(g)$ and $\std_X(g)$ denote the root mean square and the standard deviation of $g(x)$ over $x\in X$. The indices are computed in four steps: pruning, edge description, fidelity and separability evaluation, and aggregation. Each step is deterministic; Appendix~\ref{app:design} motivates the design choices.

\paragraph{Step 1: pruning.} Following pykan \citep{liu2025kan}, the output node has importance 1, an edge from $i$ to $j$ has importance $\std_X(\phi_{ij})/\std_X(z_j)$ times that of node $j$, and a node's importance is the sum over its outgoing edges. Edges and nodes below a threshold $t$ are removed, and their mean output over $X$ is added to the bias of the node they fed. Among 12 thresholds ranging from $10^{-3}$ to $10^{-1}$, we select the largest that reduces test $R^2$ by at most 0.01. Remaining edges are \emph{live}; $n$ is their number, and $N$ denotes the pruned network from here on.

\begin{figure}[t]
\centering
\includegraphics[width=\textwidth]{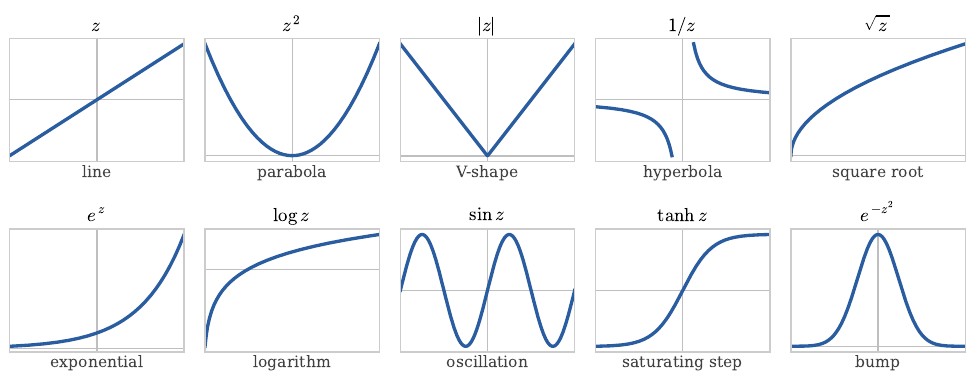}
\caption{The function library $\mathcal{G}$ of Step~2, in the order used to break ties, with the family of curves each entry describes. Under the affine wrapper of Eq.~\eqref{eq:edge}, each curve can be shifted, stretched and flipped, so $\sin$ also covers the cosine and $\tanh$ the logistic sigmoid. An edge is \emph{linear} when its description is $z$ and \emph{nonlinear} when it is any other entry; Appendix~\ref{app:design} motivates the choice of library.}
\label{fig:library}
\end{figure}

\paragraph{Step 2: edge description.} Each live edge with input $u$ is described as
\begin{equation}
\hat\phi(u) = c\,g(au+b)+d, \qquad g \in \mathcal{G},
\label{eq:edge}
\end{equation}
where $\mathcal{G}$ is a library of familiar functions (Figure~\ref{fig:library}), $a$ and $b$ shift and stretch the input, and $c$ and $d$ scale and shift the output. The wrapper lets one entry describe a family of curves: a parabola with any vertex and opening, or a sine with any period, phase and amplitude. A constant description ($\hat\phi = d$) is also permitted. We fit each library function to the edge outputs $v_e$ on $X$ using variable projection: $(c,d)$ are estimated by least squares, while $(a,b)$ are optimized by Levenberg--Marquardt from 50 fixed initializations; fits that are non-finite on the observed inputs, for instance a logarithm of a negative argument, are discarded. We select the description with the smallest \emph{relative error} $\RMS(\text{fit}-v_e)/\std(v_e)$. Because several nonlinear functions can approximate a line ($\sin\varepsilon u \approx \varepsilon u$), fits with errors within $10^{-3}$ are treated as tied, with preference given to the simpler function (the order of Figure~\ref{fig:library}). An edge whose output varies by less than $10^{-8}$ is a constant. We write $\Nh$ for $N$ with every live edge replaced by its description and the same biases; $\Nh$ is the network a reader would evaluate when reading each edge as the familiar curve it most resembles.

\paragraph{Step 3a: fidelity.} Fidelity compares the description with the network at the output:
\begin{equation}
F = \max\Big(0,\; 1 - \frac{\RMS_X(\Nh - N)}{\std_X(N)}\Big).
\label{eq:F}
\end{equation}
The ratio is the normalized root-mean-square error (NRMSE) between the description and the original network. $F=1$ indicates an exact description; $F=0$ indicates a description whose error is at least that of predicting the mean of $N$, or one assigned zero fidelity because more than 1\% of its outputs are non-finite.

Fidelity answers the question: if a reader evaluates the network by reading each edge as its familiar curve, how close is the result to what the network actually computes? A value of $F=0.9$ means that the output computed from the descriptions deviates from the network's output by 10\% of the output's spread, in root-mean-square terms. Fidelity is measured at the output rather than averaged over edges because edge errors do not matter equally: an error on an edge whose output is small relative to its node, or that later edges flatten, has little effect, whereas an error on an edge followed by steep edges is amplified (Appendix~\ref{app:proofs} bounds this propagation). Measuring at the output weighs each edge's error by its actual effect on what the reader is trying to compute. $F$ compares the description with the network, not with the data or with any reference formula: it describes how well the network's own computation is captured by familiar curves, and it is high even for a network that fits its data poorly if that network is built from familiar curves.

\paragraph{Step 3b: separability.} The \emph{dependence set} of a node is the set of network inputs it depends on, identified by tracing backward through live, nonconstant edges; $d$ is the size of the output's dependence set. For a live edge $e$, $m_e$ is the size of the dependence set of the node it leaves, i.e., the number of original inputs on which that edge depends. An edge is \emph{nonlinear} when its description is neither constant nor linear. Its \emph{mixing} is $\mu_e = (m_e-1)/(d-1)$ if $e$ is nonlinear and $d\geq 2$, and $\mu_e=0$ otherwise, and the separability of the network is
\begin{equation}
S = 1 - \frac{1}{n}\sum_{e\ \text{live}} \mu_e .
\label{eq:S}
\end{equation}
Here $n$ is the total number of live edges retained after pruning (Step~1), and the sum includes all such edges; thus, $S$ is one minus their average mixing penalty, a property of the network's typical edge that does not grow with the number of edges. A nonlinear edge that reads a single input has $\mu_e = 0$, and one that reads every input has $\mu_e=1$. Linear edges are treated as separable, since a linear function of a sum is a sum of linear functions. Because $1\leq m_e\leq d$, the excess $m_e-1$ ranges from 0 to $d-1$, and dividing by $d-1$ maps it onto $[0,1]$ for every $d$, so that $S\in[0,1]$ and a fully mixing edge carries the same penalty whatever the input dimensionality (Appendix~\ref{app:design}). For example, a network that forms $h=ax_1+bx_2$ with two straight-line edges and squares $h$ with a third has $n=3$ and $S=1-1/3=2/3$.

Separability answers the question: at what share of the steps of reading the network must a reader carry a value that combines several inputs into a curve? A nonlinear edge on a single input can be read as a graph of that input; one on a mixture cannot be understood without first forming the mixture, and the effect of each input then depends on the others. $S=1$ (with $d\geq2$) holds exactly when every nonlinear edge reads a single input; nodes that combine inputs then pass on only straight lines, so the network computes a sum of univariate functions of its inputs, one term per input, which a reader can follow one input at a time. Lower values indicate that a larger share of the edges acts on combined values, and the penalty grows with how many inputs are combined. $S$ is a property of how the network computes its function, not of the function: an additive function computed through mixed hidden nodes has $S<1$ (Section~\ref{sec:example}), and an interaction such as a product cannot be computed with $S=1$.

\paragraph{Step 4: the indices.}
\begin{equation}
\KIe = F\cdot S, \qquad \KIn = F \cdot S\cdot \frac{k}{k+n}.
\label{eq:ki}
\end{equation}
Both indices score the whole network. $\KIe$ scores the quality of its edge descriptions independently of their number: $F$ measures their combined error at the output, and $S$ averages their mixing over edges. $\KIn$ additionally accounts for the number of edges, since a reader must evaluate every live edge; together they serve as proxies for simulatability. In the size factor, $k>0$ is a constant: the factor is 1 for an empty network and halves at $n = k$. The multiplicative form prevents a high score on one component from compensating for poor fidelity on another. Because $k$ controls only the edge-count penalty and does not affect $\KIe$, it can be calibrated for a given task without access to a reference formula.

Appendix~\ref{app:proofs} gives formal properties of both indices.

\section{Experiments}
\label{sec:exp}

\subsection{Setup}
\label{sec:setup}

We use \emph{law} to denote a known target function used to generate training data. We use 40 laws in three groups (Appendix Table~\ref{tab:laws}): 11 \emph{controlled} laws with two inputs designed to isolate particular properties of the indices, labelled by letters; 23 equations of the AI Feynman benchmark \citep{udrescu2020} with 2 to 9 inputs, labelled by their benchmark numbers; and 6 \emph{complex} test functions that present greater approximation challenges for small networks, Friedman \#1--\#3 \citep{friedman1991}, Ackley \citep{ackley1987}, sinc and Vladislavleva-4 \citep{vladislavleva2009}. Inputs are drawn uniformly from each law's ranges, and the indices are computed on the training inputs. Networks are efficient-kan networks with one output, trained by full-batch Adam (Appendix~\ref{app:design}). Each law gets the same 54 settings: 9 hidden layouts with one to four layers (none, $[2]$, $[4]$, $[8]$, $[16]$, $[3,3]$, $[8,8]$, $[4,4,4]$, $[8,8,8]$), 3 grid sizes and 2 sparsity weights, all with seed 0. We define a network as \emph{accurate} when its test $R^2$ is at least 0.99; subsequent analyses include only accurate networks (1{,}812 of 2{,}160). We use $k=10$ except where Section~\ref{sec:sens} varies it. Rank correlations are Spearman correlations \emph{within laws}: ranks are centered within each law before pooling to avoid confounding comparisons with differences across laws.

\subsection{Controlled Laws}
\label{sec:controlled}

We first assess whether the indices capture their intended properties on the 11 controlled laws, whose ideal description is known. For each, we trained one small network whose layout follows the law's structure (test $R^2 \geq 0.9999$): no hidden layer for the additive laws, one hidden node for \net{E}, two for the product \net{G}, and one hidden layer of three nodes for \net{H} and \net{M}. We compare its scores with those of larger networks from the parameter sweep.

\begin{table}[t]
\centering
\small
\setlength{\tabcolsep}{3.4pt}
\begin{tabular*}{\textwidth}{@{\extracolsep{\fill}}llcccccc@{\hspace{12pt}}c@{}ccccc@{}}
\toprule
& & \multicolumn{6}{c}{Minimal network} && \multicolumn{5}{c}{Large networks (3--4 layers, medians)} \\
\cmidrule(lr){3-8}\cmidrule(l){10-14}
& Law & $h$ & $n$ & $F$ & $S$ & $\KIe$ & $\KIn$ && $n$ & $F$ & $S$ & $\KIe$ & $\KIn$ \\
\midrule
\multicolumn{14}{@{}l}{\emph{Separate library pieces}}\\
\net{A} & $x_1^2 + 3x_2$ & 0 & 2 & 1.000 & 1 & \textbf{1.000} & \textbf{0.833} && 43 & 0.960 & 0.432 & \textbf{0.414} & \textbf{0.088} \\
\net{C} & $x_1^2 + \sin \pi x_2$ & 0 & 2 & 0.996 & 1 & \textbf{0.996} & \textbf{0.830} && 42 & 0.842 & 0.385 & \textbf{0.330} & \textbf{0.061} \\
\net{D} & $\sin\pi x_1 + e^{x_2}$ & 0 & 2 & 0.996 & 1 & \textbf{0.996} & \textbf{0.830} && 44 & 0.931 & 0.351 & \textbf{0.297} & \textbf{0.056} \\
\multicolumn{14}{@{}l}{\emph{Inputs mixed before a curve}}\\
\net{E} & $(x_1+x_2)^2$ & 1 & 3 & 0.999 & 2/3 & \textbf{0.666} & \textbf{0.512} && 41 & 0.853 & 0.265 & \textbf{0.229} & \textbf{0.040} \\
\net{H} & $\exp(\sin\pi x_1 + x_2^2)$ & 3 & 9 & 0.750 & 2/3 & \textbf{0.500} & \textbf{0.263} && 42 & 0.783 & 0.287 & \textbf{0.210} & \textbf{0.038} \\
\multicolumn{14}{@{}l}{\emph{Products}}\\
\net{G} & $x_1x_2$ & 2 & 6 & 0.896 & 2/3 & \textbf{0.597} & \textbf{0.373} && 48 & 0.828 & 0.236 & \textbf{0.209} & \textbf{0.034} \\
\net{M} & $\sin(\pi x_1)\, e^{x_2}$ & 3 & 9 & 0.517 & 2/3 & \textbf{0.345} & \textbf{0.181} && 51 & 0.836 & 0.248 & \textbf{0.221} & \textbf{0.033} \\
\multicolumn{14}{@{}l}{\emph{Edges increasingly far from the library}}\\
\net{L} & $x_1^3 - x_1 + x_2$ & 0 & 2 & 0.970 & 1 & \textbf{0.970} & \textbf{0.808} && 40 & 0.933 & 0.354 & \textbf{0.327} & \textbf{0.059} \\
\net{I} & $x_1\sin 3x_1 + x_2^2$ & 0 & 2 & 0.933 & 1 & \textbf{0.933} & \textbf{0.777} && 43 & 0.724 & 0.305 & \textbf{0.223} & \textbf{0.039} \\
\net{K} & $e^{-x_1^2}\cos 6x_1 + |x_2|$ & 0 & 2 & 0.792 & 1 & \textbf{0.792} & \textbf{0.660} && 43 & 0.564 & 0.319 & \textbf{0.154} & \textbf{0.028} \\
\net{J} & $\sin 5x_1^2 + x_2$ & 0 & 2 & 0.683 & 1 & \textbf{0.683} & \textbf{0.569} && 41 & 0.586 & 0.388 & \textbf{0.215} & \textbf{0.039} \\
\bottomrule
\end{tabular*}
\caption{Controlled laws. Left: one small network per law, whose layout follows the law's structure ($h$ hidden nodes, $n$ live edges, fidelity $F$, separability $S$ and both indices). Right: the law's accurate networks with three or four layers (hidden layouts $[3,3]$, $[8,8]$, $[4,4,4]$ and $[8,8,8]$), about five to twenty times larger than the minimal ones; medians of $n$, $F$, $S$ and both indices.}
\label{tab:controlled}
\end{table}

The left half of Table~\ref{tab:controlled} illustrates how the indices respond to the targeted structural properties. For \emph{separate library pieces}, $\KIe\approx 1$, while $\KIn \approx 10/12$ reflects the two-edge size penalty. When \emph{inputs are mixed before a curve}, one of three edges in \net{E} reads both inputs, so $S=2/3$ despite the high fidelity of the description; \net{H} mixes the same way in a larger, less exactly described network. \emph{Products} are formed by nonlinear edges on input mixtures, so $S=2/3$; \net{M} also has edges the library describes poorly and scores lowest. Laws \net{L}, \net{I}, \net{K} and \net{J} share one structure, so $S$ and $n$ are equal; their first-edge functions are progressively less well approximated by the library, producing corresponding reductions in $F$ and both indices.

The right half shows the same laws learned by the 3--4-layer networks of the sweep, which retain 40--51 edges after pruning (medians). Their $\KIn$ falls with size, as intended, to 0.03--0.09; over all of a law's accurate sweep networks, the minimal network is within 0.01 of the highest $\KIn$ for seven of the 11 laws (Appendix Table~\ref{tab:perlaw}). Among these 3--4-layer networks, $\KIe$, which has no size term, is highest for the additive laws whose pieces are library functions (\net{A}, \net{C}, \net{D}, \net{L}; 0.30--0.41). They also exhibit reduced separability even for additive target laws: median $S$ is 0.31--0.43 for the seven additive laws, against 0.24--0.29 for the laws that require mixing, because hidden layers mix inputs that the law keeps apart. Fidelity still distinguishes laws whose learned edge functions are poorly approximated by the library (median 0.56--0.72 for \net{I}, \net{J}, \net{K}, against 0.84--0.96 for \net{A}, \net{C}, \net{D}, \net{L}).

\subsection{Spread at Fixed Accuracy}
\label{sec:spread}

\begin{table}[t]
\centering
\small
\setlength{\tabcolsep}{4pt}
\begin{tabular*}{\textwidth}{@{\extracolsep{\fill}}ccccccc@{}}
\toprule
Layers & Nets & $n$ & $F$ & $S$ & $\KIe$ & $\KIn$ \\
\midrule
1 & 48 & 2 & 0.992 & 1.000 & 0.992 & 0.827 \\
2 & 861 & 16 & 0.919 & 0.810 & 0.719 & 0.261 \\
3 & 445 & 38 & 0.907 & 0.472 & 0.394 & 0.086 \\
4 & 458 & 62 & 0.905 & 0.282 & 0.245 & 0.030 \\
\bottomrule
\end{tabular*}
\caption{Accurate networks of all 40 laws by number of layers: network counts and median values of $n$, $F$, $S$, and both indices.}
\label{tab:depth}
\end{table}

Predictive accuracy does not determine the indices: the median range of $\KIn$ within a law is 0.66 for the controlled laws, 0.40 for the AI Feynman laws and 0.47 for the complex functions (0.85, 0.63 and 0.61 for $\KIe$). Network size accounts for some, but not all, of this variation: among the 345 groups of networks sharing a law and an edge count, $\KIe$ differs by more than 0.05 in 65\% and $\KIn$ in 44\%.

Table~\ref{tab:depth} shows how the terms change as networks grow: fidelity changes relatively little beyond one layer, whereas separability decreases as deeper edges operate on nodes that already combine multiple inputs. $\KIe$ follows a similar trend (within-law correlation with edge count $-0.64$, against $-0.65$ for $S$ and $-0.12$ for $F$); $\KIn$ adds size, as intended. The edge descriptions have the lowest fidelity for accurate networks trained on Ackley and sinc (median $F$ 0.38 and 0.58).

This variation is reasonably stable across random initializations: after retraining ten settings per law with four additional seeds, the median correlation between the settings' scores under two seeds is 0.87 for $\KIn$ and 0.76 for $\KIe$ (intraclass correlation coefficients, ICCs, of 0.89 and 0.88).

\subsection{Five Networks of One Law}
\label{sec:example}

\begin{figure}[t]
\centering
\includegraphics[width=\textwidth]{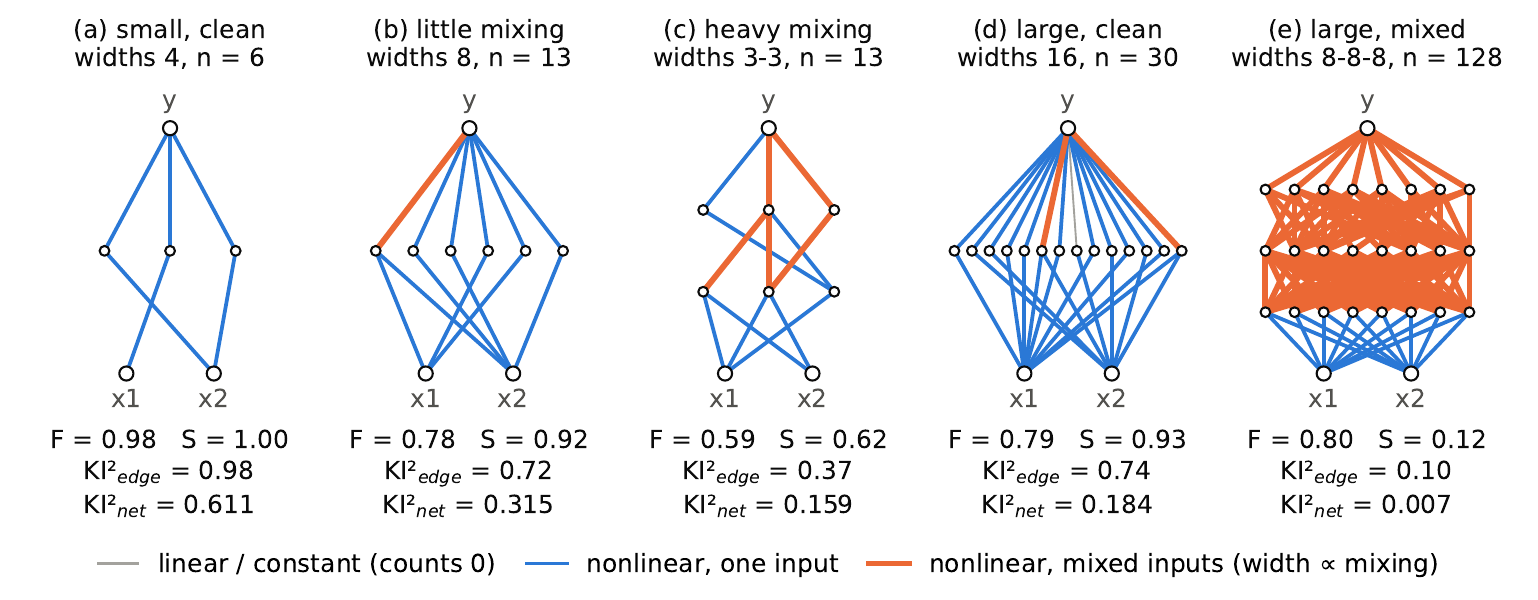}
\caption{The five networks of Table~\ref{tab:example} after pruning, inputs at the bottom and output at the top. Gray denotes a linear or constant edge (no mixing); blue denotes a nonlinear edge depending on one original input; orange denotes a nonlinear edge depending on both $x_1$ and $x_2$, with width proportional to its mixing $\mu_e$.}
\label{fig:example-graphs}
\end{figure}

\begin{figure}[t]
\centering
\begin{minipage}[b]{0.48\textwidth}
\centering
\includegraphics[width=\linewidth]{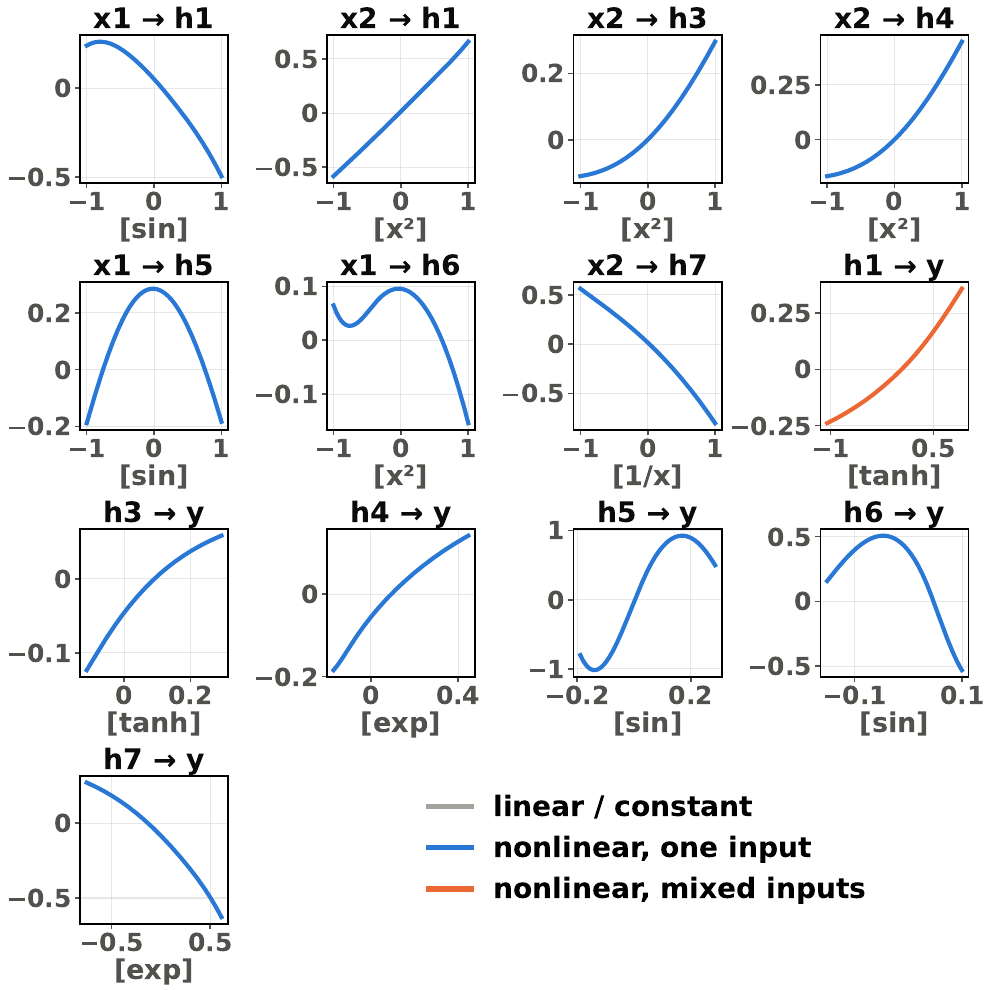}\\[2pt]
\small (b) $[8]$, 13 edges, $S=0.92$
\end{minipage}\hfill
\begin{minipage}[b]{0.48\textwidth}
\centering
\includegraphics[width=\linewidth]{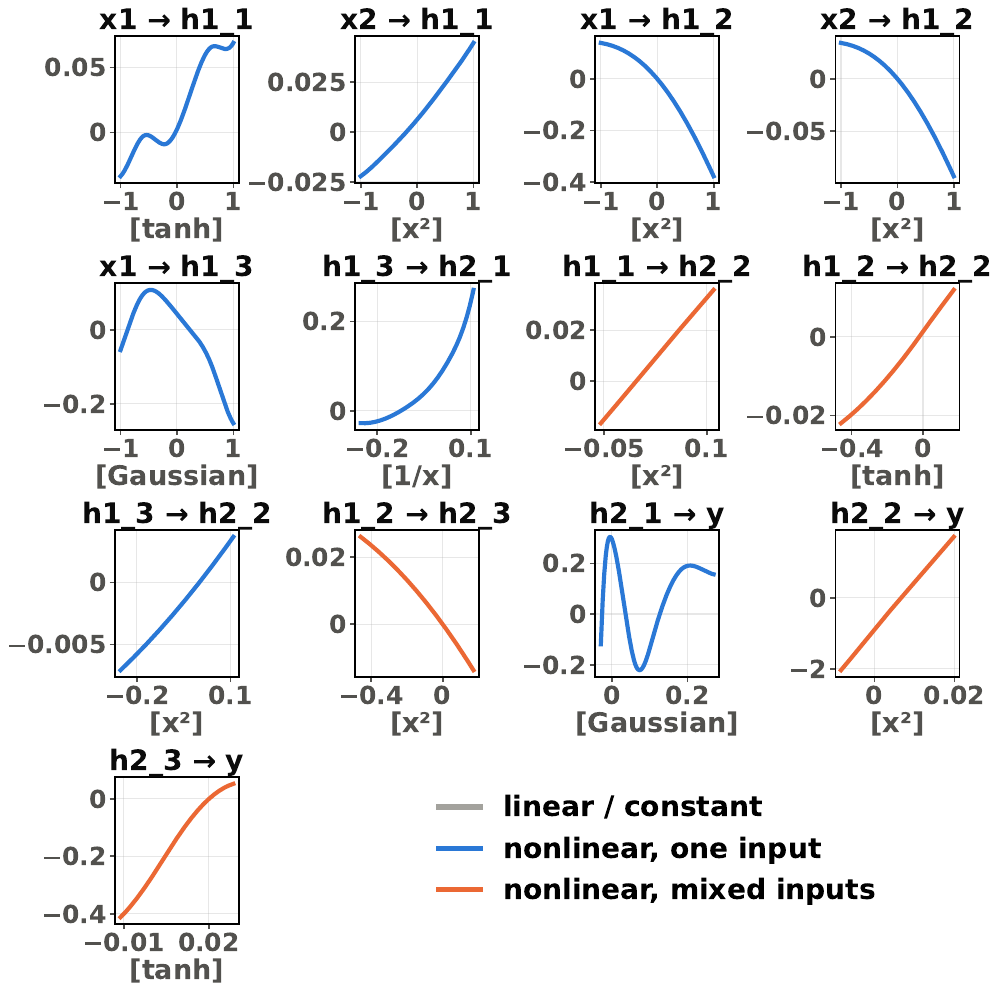}\\[2pt]
\small (c) $[3,3]$, 13 edges, $S=0.62$
\end{minipage}
\caption{Every edge of networks (b) and (c), drawn as in the reader study: one row per node, labelled with its bias, and one panel per incoming edge over the range its input takes on the training data. In (b), the target structure can be identified from the rows: $h_5$ is a bump in $x_1$ and the edge $h_5\to y$ is sinusoidal, together approximating the law's $x_1$ term, while $x_2$ reaches the output through near-monotone edges. In (c), the first-layer nodes $h1\_1$ and $h1\_2$ each sum curves of $x_1$ and $x_2$, so every nonlinear edge after them acts on a mix of both inputs, and the oscillating edge $h2\_1\to y$ no longer aligns with an individual term of the target law.}
\label{fig:example-edges}
\end{figure}

\begin{figure}[t]
\centering
\includegraphics[width=.8\textwidth]{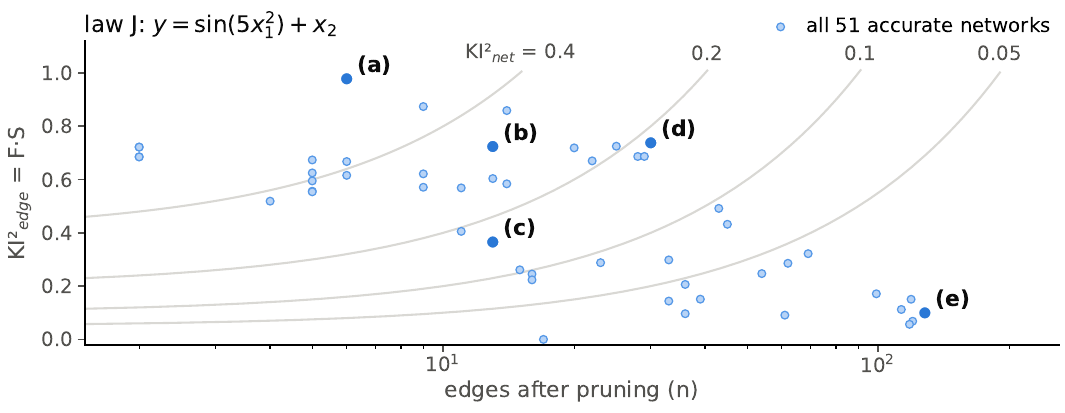}
\caption{All 51 accurate networks of law \net{J}: $\KIe$ against the number of live edges $n$ (log scale). Grey curves join points of equal $\KIn = \KIe\cdot k/(k+n)$ with $k=10$. Labels mark the networks of Table~\ref{tab:example}.}
\label{fig:example-plane}
\end{figure}

The spread above is summarized over many laws. To see what it consists of inside one law, we follow five accurate networks trained on law \net{J} (Table~\ref{tab:controlled}), whose $x_1$ term is a curve outside the library, and examine how the indices separate edge-description quality from network size. The law is additive, so an exact network needs no mixing: input mixing in these learned networks reflects their representations rather than a requirement of the target law. Table~\ref{tab:example} lists the five networks, Figure~\ref{fig:example-graphs} visualizes their structures, Figure~\ref{fig:example-edges} shows the edge plots of two of them, drawn as the reader of Section~\ref{sec:reader} sees networks, and Figure~\ref{fig:example-plane} locates them among the 51 accurate networks for this law.

\begin{table}[t]
\centering
\small
\setlength{\tabcolsep}{3.5pt}
\begin{tabular*}{\textwidth}{@{\extracolsep{\fill}}llcccccc@{}}
\toprule
& Network & Hidden & $n$ & $F$ & $S$ & $\KIe$ & $\KIn$ \\
\midrule
(a) & small, clean & $[4]$ & 6 & 0.98 & 1.00 & 0.98 & 0.611 \\
(b) & little mixing & $[8]$ & 13 & 0.78 & 0.92 & 0.72 & 0.315 \\
(c) & heavy mixing & $[3,3]$ & 13 & 0.59 & 0.62 & 0.37 & 0.159 \\
(d) & large, clean & $[16]$ & 30 & 0.79 & 0.93 & 0.74 & 0.184 \\
(e) & large, mixed & $[8,8,8]$ & 128 & 0.80 & 0.12 & 0.10 & 0.007 \\
\bottomrule
\end{tabular*}
\caption{Five accurate networks for law \net{J}: hidden-layer layout before pruning, live edge count $n$ after pruning, fidelity, separability, and both indices.}
\label{tab:example}
\end{table}

\paragraph{A faithful composition.} Network (a) retains six edges, all nonlinear and each reading a single input, so $S=1$. Its description is almost exact ($F=0.98$), although the law's $x_1$ term is not directly represented by a single library function: the network splits it into a bump in $x_1$ followed by a sine, two edges that the library describes well. It therefore scores higher at both levels than the two-edge minimal network of Table~\ref{tab:controlled} ($F=0.68$, $\KIn=0.569$), whose single $x_1$ edge must carry the whole term, and it achieves the highest $\KIn$ among networks trained on this law ($\KIn=0.611$). By this measure, a hidden layer can therefore improve the index when it decomposes an unfamiliar function into a composition of familiar functions.

\paragraph{Size at equal edge quality.} Networks (b) and (d) have nearly the same $\KIe$, 0.72 and 0.74: their edge descriptions have similar fidelity, and nearly all edges depend on a single input. Network (d) keeps 30 edges against 13, so its $\KIn$ is 0.18 against 0.31. $\KIe$ captures edge-description quality, while $\KIn$ additionally penalizes the number of edges a reader must evaluate.

\paragraph{Mixing at equal size.} Networks (b) and (c) both keep 13 edges, so their size factor is the same, $10/23$. In (b), only one hidden node receives both inputs, so only one edge mixes inputs (Figure~\ref{fig:example-graphs}). Network (c) sends both inputs into two of its first-layer nodes, and five nonlinear edges downstream act on the mix. This lowers $S$ from 0.92 to 0.62, and (c) is also less faithful ($F$ 0.59 against 0.78), because its mixed edges, such as the oscillating $h2\_1\to y$ in Figure~\ref{fig:example-edges}, are poorly approximated by library functions. $\KIe$ decreases from 0.72 to 0.37, and $\KIn$ falls from 0.31 to 0.16. At fixed network size, $\KIn$ therefore remains sensitive to the structure of the learned edge functions. The edge plots illustrate the potential implications for a reader: in (b), each row can be followed one input at a time and the terms of the law are visible, whereas in (c), a reader must carry a combined value of $x_1$ and $x_2$ through every later edge.

\paragraph{Mixing at scale.} Networks (d) and (e) are similarly faithful ($F=0.79$ and $0.80$), so fidelity alone cannot tell them apart. The wide one-layer network (d) keeps its edges unmixed, with only 2 of 30 acting on a mix, whereas in the deep network (e), 112 of 128 edges act on a mix, so $S=0.12$ and both indices are near zero. In this example, the deeper representation produces substantially more mixing than the wider one-layer representation, which matches the fall of separability with depth in Table~\ref{tab:depth}.

\paragraph{Reading the plane.} $\KIn$ is a function of the two coordinates of Figure~\ref{fig:example-plane}: the vertical axis reflects aggregate edge-description quality, while the horizontal axis represents network size, so the plane separates the two causes of a low $\KIn$. At a fixed size, $\KIe$ spreads widely; at 13 edges it runs from 0.37 to 0.72. Thus, $\KIe$ is not merely a proxy for edge count, although larger networks of this law tend to mix more. The level curves quantify the size penalty: holding $\KIn$ at 0.2 needs $\KIe=0.4$ at 10 edges and $\KIe=1.0$ at 40 edges, so beyond about 40 edges no network of this law can reach $\KIn=0.2$, regardless of edge-description quality. The plane is meaningful within one law; pooled across laws, height would also reflect how hard each law is to describe. In the reader study below, law \net{J} is also one where both indices correlate strongly with reader performance ($+0.69$ for $\KIn$ and $+0.71$ for $\KIe$; Figure~\ref{fig:reader}).

\subsection{Comparison with a Variance-Based Index}
\label{sec:variance}

The five networks of law \net{J} compute nearly the same function but differ widely in how they compute it. This is the distinction that separates \KIt{} from the closest prior index for KANs (Section~\ref{sec:related}). \citet{mbasso2026} measure the interpretability of a KAN by the main-effect variance share
\[
\rho_{\mathrm{main}} = \frac{\sum_i \mathrm{Var}\big(f_i(X_i)\big)}{\mathrm{Var}\big(\hat f(X)\big)},
\]
with main effects $f_i(x_i)=\mathbb{E}[\hat f(X)\mid X_i=x_i]-\mathbb{E}[\hat f(X)]$. It is the fraction of the model's output variance explained by a sum of one-variable functions. They estimate $f_i$ by projecting their one-layer, branched KAN onto its first-layer edge functions, which recovers the conditional expectations above when those functions are rich enough. A value of 1 means an additive model and a value of 0 means pure interaction.

This quantity is defined by the function a network computes, not by how the network computes it. Since the main-effect part is an orthogonal projection, it moves by at most the network's error, so all accurate networks of one law share approximately the law's own value. Table~\ref{tab:variance} gives this value for the controlled laws, computed by quadrature for inputs uniform on $[-1,1]^2$, next to the network-level index of the law's networks from Table~\ref{tab:controlled} and the range of $\KIn$ over all its accurate networks in the sweep.

\begin{table}[t]
\centering
\small
\setlength{\tabcolsep}{4pt}
\begin{tabular*}{\textwidth}{@{\extracolsep{\fill}}lcccc@{}}
\toprule
& & \multicolumn{3}{c}{$\KIn$} \\
\cmidrule(l){3-5}
Law & $\rho_{\mathrm{main}}$ & Minimal & Large & Range \\
\midrule
\net{A} & 1.00 & 0.833 & 0.088 & 0.01--0.83 \\
\net{C} & 1.00 & 0.830 & 0.061 & 0.01--0.83 \\
\net{D} & 1.00 & 0.830 & 0.056 & 0.01--0.83 \\
\net{L} & 1.00 & 0.808 & 0.059 & 0.00--0.81 \\
\net{I} & 1.00 & 0.777 & 0.039 & 0.00--0.78 \\
\net{K} & 1.00 & 0.660 & 0.028 & 0.00--0.66 \\
\net{J} & 1.00 & 0.569 & 0.039 & 0.00--0.61 \\
\net{H} & 0.92 & 0.263 & 0.038 & 0.01--0.51 \\
\net{M} & 0.76 & 0.181 & 0.033 & 0.00--0.37 \\
\net{E} & 0.29 & 0.512 & 0.040 & 0.00--0.51 \\
\net{G} & 0.00 & 0.373 & 0.034 & 0.01--0.40 \\
\bottomrule
\end{tabular*}
\caption{Main-effect variance share $\rho_{\mathrm{main}}$ of each controlled law, which every accurate network of the law approximately inherits, and $\KIn$ of the law's minimal network, the median of its 3--4-layer networks (Large), and the range over all its accurate networks of the 54-setting sweep.}
\label{tab:variance}
\end{table}

Three differences follow. First, $\rho_{\mathrm{main}}$ cannot rank networks of one task: it is 1 for every accurate network of the seven additive laws, whose $\KIn$ ranges from near 0 to 0.83, including deep networks that mix the inputs although the law does not require it (Section~\ref{sec:example}). Second, it does not see whether the edges are familiar functions: laws \net{A}, \net{K} and \net{J} all score 1, while their minimal networks differ in fidelity (1.00, 0.79 and 0.68) because the $x_1$ edges of \net{K} and \net{J} match no library function. Third, it judges interactions by the law rather than by their cost to a reader: the product \net{G} scores 0, yet its six-edge minimal network forms the product from two sums and two squares and has $\KIn=0.373$, above the median 3--4-layer network of every additive law, while \net{M} scores 0.76 although its minimal network is the least faithful of all.

The two measures therefore answer different questions and can be reported together. $\rho_{\mathrm{main}}$ characterizes how additive the learned function is, which is largely a property of the task; \KIt{} compares the networks that represent it, which is the choice available to a practitioner once accuracy is reached.

\subsection{Exploratory Reader Study}
\label{sec:reader}

The example and the comparison show that \KIt{} separates networks that compute the same function. We next investigate whether these differences correspond to output-simulation difficulty. For 14 laws covering every structure above, we chose 12 accurate networks with at most 40 live edges, spanning a wide range of sizes and structures and excluding near-duplicates. The reader was Claude Sonnet 5.5 at medium reasoning effort without tool access, in a fresh conversation per request; it received one image of each pruned network, with one row per node, one panel per incoming edge and each node labelled with its bias, but no symbolic formula and no law. As in \citet{hase2020}, the reader estimated the network output for six input points, by reading values off the plots, adding each row and passing node values forward (Appendix~\ref{app:prompt} shows a sample prompt). Each prompt was answered twice, independently. We score each answer by $-\log_{10}\mathrm{NRMSE}$ relative to the network's own outputs, with the NRMSE normalized by the standard deviation of the network's output on the evaluation points and clipped to $[10^{-4},10]$, and a network's score is the mean of its two answers.

\paragraph{Analysis.} Every correlation is computed within laws: networks are ranked within each law (tied values share their average rank), the ranks are centered, and the 168 networks are pooled into one Spearman correlation. The partial correlation regresses the centered ranks of a measure and of the reader score on the centered ranks of the edge count and of test error, and correlates the residuals; it tests whether a measure predicts the reader beyond network size and accuracy. Networks of one law are not independent, so confidence intervals come from a law-level cluster bootstrap: 10{,}000 resamples of the 14 laws with replacement, a law drawn twice entering as two separate groups. We report percentile intervals, which differ from bias-corrected and accelerated intervals by at most 0.02 here; a difference between two measures is computed on the same resamples. We also treat each law's correlation as one observation and test the 14 per-law values against zero with a two-sided sign test and a Wilcoxon signed-rank test.

\begin{table}[t]
\centering
\small
\setlength{\tabcolsep}{4pt}
\begin{tabular*}{\textwidth}{@{\extracolsep{\fill}}lccccc@{}}
\toprule
Measure & Within-law $\rho$ [95\% CI] & Partial $\rho$ [95\% CI] & Laws with $\rho>0$ & Sign test $p$ & Wilcoxon $p$ \\
\midrule
$\KIn$ & $+0.43$ [$+0.29$, $+0.56$] & $+0.36$ [$+0.23$, $+0.49$] & 12 of 14 & 0.013 & 0.002 \\
$\KIe$ & $+0.42$ [$+0.29$, $+0.55$] & $+0.41$ [$+0.30$, $+0.53$] & 13 of 14 & 0.002 & 0.002 \\
$S$ & $+0.38$ [$+0.23$, $+0.52$] & $+0.38$ [$+0.23$, $+0.53$] & 13 of 14 & 0.002 & $<0.001$ \\
$F$ & $+0.25$ [$+0.08$, $+0.41$] & $+0.27$ [$+0.13$, $+0.41$] & 11 of 14 & 0.057 & 0.035 \\
\midrule
\multicolumn{6}{@{}l}{\emph{Consistency of the reader}}\\
\multicolumn{5}{@{}l}{Answer 1 vs.\ answer 2 (within-law $\rho$)} & $+0.52$ [$+0.37$, $+0.66$] \\
\multicolumn{5}{@{}l}{Reliability of the mean of two (Spearman--Brown)} & 0.68 [0.54, 0.79] \\
\multicolumn{5}{@{}l}{$\KIn$ vs.\ a single answer (within-law $\rho$)} & $+0.33$ [$+0.18$, $+0.45$] \\
\bottomrule
\end{tabular*}
\caption{Reader study (168 networks, 14 laws). Top: within-law Spearman correlation with the reader's score (mean of two answers), partial correlation controlling for edge count and test error, both with law-level cluster-bootstrap intervals, and per-law tests of the 14 within-law correlations against zero. Bottom: agreement between the reader's two independent answers to the same prompt.}
\label{tab:reader}
\end{table}

\begin{figure}[t]
\centering
\includegraphics[width=0.6\textwidth]{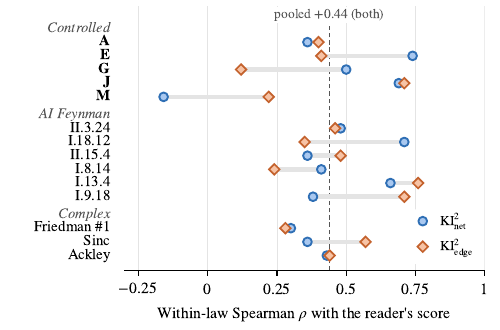}
\caption{Reader study. Per law, Spearman correlation across its 12 networks between the reader's score and $\KIn$ (circles) or $\KIe$ (diamonds); bars join the two. Dashed: correlation of $\KIn$ pooled within laws ($+0.43$; $+0.42$ for $\KIe$).}
\label{fig:reader}
\end{figure}

\paragraph{Results.} Both indices are associated with the reader's accuracy (Table~\ref{tab:reader}): pooled within laws, $\KIn$ correlates at $+0.43$ and $\KIe$ at $+0.42$, and the relation holds in each group of laws ($+0.31$ to $+0.50$). Most of the association remains once size and accuracy are removed ($+0.36$ and $+0.41$), and the per-law correlations are positive in 12 and 13 of the 14 laws. Separability exhibits the strongest association among the individual terms. The reader shows moderate consistency: its two independent answers produce correlated within-law rankings ($+0.52$), giving their mean a reliability of 0.68. Response variability therefore attenuates the observed correlations, which fall to $+0.33$ with a single answer per network.

\paragraph{Baselines.} We compared the indices with simpler measures computed on the same networks: the number of edges; the number of nonlinear edges, whose library description is neither constant nor linear; test error, $1-R^2$ on the test set; the main-effect share $\rho_{\mathrm{main}}$ of Section~\ref{sec:variance}, estimated as the sum of the first-order Sobol indices of the network under the law's input distribution (pick-freeze estimator, 20{,}000 samples); and Friedman's H-statistic \citep{friedman2008}, the share of the output's variation due to interactions of an input with all others, averaged over inputs (partial dependence on 300 points). A larger value of each makes a network harder to read, except $\rho_{\mathrm{main}}$; we flip the signs of the others so that a positive correlation is the expected direction. On the controlled laws, the networks' $\rho_{\mathrm{main}}$ matches that of the law itself, as argued in Section~\ref{sec:variance}: median 1.00 against 1.00 for \net{A}, 0.31 against 0.29 for \net{E}, 0.00 against 0.00 for \net{G}, and 0.75 against 0.76 for \net{M}.

\begin{table}[t]
\centering
\footnotesize
\setlength{\tabcolsep}{2.5pt}
\begin{tabular*}{\textwidth}{@{\extracolsep{\fill}}lcccccc@{}}
\toprule
Baseline & Within-law & $\KIn-{}$ & $\KIe-{}$ & $\KIn$, & Baseline, & Laws with $\KIn$ \\
(higher = easier) & $\rho$ & baseline & baseline & baseline removed & $\KIn$ removed & higher (Wilcoxon $p$) \\
\midrule
Fewer edges & $+0.28$ & $+0.15$ & $+0.14$ & $+0.35$ & $-0.07$ & 12 of 14 (0.002) \\
 & {\scriptsize[$+0.16$, $+0.41$]} & {\scriptsize[$+0.08$, $+0.22$]} & {\scriptsize[$-0.02$, $+0.31$]} & {\scriptsize[$+0.22$, $+0.48$]} & {\scriptsize[$-0.25$, $+0.07$]} & \\[2pt]
Fewer nonlinear edges & $+0.29$ & $+0.14$ & $+0.14$ & $+0.34$ & $-0.05$ & 12 of 14 (0.002) \\
 & {\scriptsize[$+0.16$, $+0.42$]} & {\scriptsize[$+0.07$, $+0.21$]} & {\scriptsize[$-0.02$, $+0.29$]} & {\scriptsize[$+0.22$, $+0.46$]} & {\scriptsize[$-0.20$, $+0.07$]} & \\[2pt]
Lower test error & $+0.08$ & $+0.35$ & $+0.34$ & $+0.43$ & $+0.06$ & 13 of 14 (0.004) \\
 & {\scriptsize[$-0.06$, $+0.22$]} & {\scriptsize[$+0.16$, $+0.53$]} & {\scriptsize[$+0.11$, $+0.57$]} & {\scriptsize[$+0.28$, $+0.56$]} & {\scriptsize[$-0.09$, $+0.22$]} & \\[2pt]
Main-effect share $\rho_{\mathrm{main}}$ & $+0.16$ & $+0.27$ & $+0.26$ & $+0.43$ & $+0.16$ & 8 of 11 (0.24) \\
 & {\scriptsize[$+0.01$, $+0.32$]} & {\scriptsize[$+0.01$, $+0.48$]} & {\scriptsize[$+0.02$, $+0.50$]} & {\scriptsize[$+0.29$, $+0.55$]} & {\scriptsize[$-0.01$, $+0.31$]} & \\[2pt]
Lower Friedman $H$ & $+0.24$ & $+0.19$ & $+0.19$ & $+0.40$ & $+0.16$ & 11 of 14 (0.09) \\
 & {\scriptsize[$+0.08$, $+0.38$]} & {\scriptsize[$-0.03$, $+0.40$]} & {\scriptsize[$+0.00$, $+0.37$]} & {\scriptsize[$+0.25$, $+0.53$]} & {\scriptsize[$-0.01$, $+0.31$]} & \\[2pt]
\bottomrule
\end{tabular*}
\caption{Baselines in the reader study. Columns: within-law Spearman correlation of each baseline with the reader's score, with 95\% law-level bootstrap intervals below each value; difference between each index and the baseline, computed on the same bootstrap resamples; partial correlation of $\KIn$ with the baseline removed and of the baseline with $\KIn$ removed; and number of laws in which $\KIn$ correlates more strongly than the baseline, with a paired Wilcoxon test over laws. In three laws (\net{G}, \net{J} and Ackley) every network has the same $\rho_{\mathrm{main}}$, so it is compared on the other 11.}
\label{tab:baselines}
\end{table}

$\KIn$ is ahead of every baseline, by $+0.14$ to $+0.35$, and the interval of the difference excludes zero for all but Friedman's H, where its lower end is $-0.03$ (Table~\ref{tab:baselines}). $\KIn$ keeps its correlation once any baseline is removed (partial $\rho$ $+0.34$ to $+0.43$), while no baseline keeps a reliable correlation once $\KIn$ is removed: the two edge counts fall to about zero, and the others to at most $+0.16$, with intervals that include zero. $\rho_{\mathrm{main}}$ and H describe the function a network computes, which is nearly the same for every accurate network of a law, while the reader works through the network's edges.

\paragraph{Per-law results.} In Figure~\ref{fig:reader}, $\KIe$ correlates positively with the reader in 13 of the 14 laws and $\KIn$ in 12. The exception for both is sinc, where every measure is near zero ($-0.16$ to $+0.02$), and for $\KIn$ also \net{M}. The two indices capture complementary factors: $\KIn$ is strongest where the reader's difficulty grows with the number of edges (\net{E}, I.18.12), $\KIe$ where it grows with mixing (I.9.18, II.15.4, Friedman \#1 and \net{M}). In law \net{M}, whose networks all form a product through edges on mixed inputs, reader accuracy was more closely associated with separability ($+0.70$), not size, and the smaller networks were the less faithful ones. $\KIn$, which also rewards being small, therefore has a slightly negative correlation ($-0.16$), whereas $\KIe$, which has no size term, stays positive ($+0.22$).

\subsection{Sensitivity}
\label{sec:sens}

\begin{table}[t]
\centering
\small
\setlength{\tabcolsep}{5pt}
\begin{tabular*}{\textwidth}{@{\extracolsep{\fill}}lccccc@{}}
\toprule
& & \multicolumn{2}{c}{$\KIn$} & \multicolumn{2}{c}{$\KIe$} \\
\cmidrule(lr){3-4}\cmidrule(lr){5-6}
Group & Laws & Median & Lowest & Median & Lowest \\
\midrule
Controlled & 11 & 0.999 & 0.909 & 0.999 & 0.717 \\
AI Feynman & 23 & 1.000 & 0.786 & 1.000 & 0.756 \\
Complex & 6 & 0.998 & 0.700 & 0.998 & 0.766 \\
\bottomrule
\end{tabular*}
\caption{Sensitivity: within-law Spearman correlation between each variant's ranking and the default one. Median: over the group's laws of each law's median over variants. Lowest: smallest value for any law and variant.}
\label{tab:sens-main}
\end{table}

We recomputed the indices for every network using $k$ values from 2.5 to 40, tie tolerances of 0--0.05, each library function removed or $z^3$ added, and fidelity on fresh inputs. Rankings are largely robust to these choices (Table~\ref{tab:sens-main}): pooled over laws, the median correlation is at least 0.982 for every variant at the network level, suggesting that $k$ can be calibrated by task with limited effects on network rankings, and at least 0.984 at the edge level except for the largest tie tolerance (0.914), which can turn a curve into a straight line and so moves $S$. Evaluating fidelity on fresh inputs yields nearly identical rankings (1.000, 0.999).

\section{Extension to Multilayer Perceptrons}
\label{sec:mlp}

The indices require only one property of a network: that its computation can be written as univariate functions on edges joined by nodes that add. KANs have this form by construction. We show that a trained ReLU multilayer perceptron (MLP) can be rewritten into it exactly and scored as it is, with the same indices. Grouping neurons that read the same input direction is an optional further step that can give a shorter description of the same network.

\subsection{Scoring an MLP as Given}

An MLP layer is usually read as linear mixing followed by a ReLU. Shifting the cut by half a step reads it as a ReLU followed by linear mixing. With pre-activations $z^\ell$,
\[
z^{1} = W^{1}x + b^{1},\qquad z^{\ell+1}_k = \sum_j W^{\ell+1}_{jk}\,\mathrm{relu}\big(z^{\ell}_j\big) + b^{\ell+1}_k .
\]
The second expression is a KAN layer: the edge from unit $j$ to unit $k$ is the univariate function $u\mapsto W^{\ell+1}_{jk}\,\mathrm{relu}(u)$, and unit $k$ adds its incoming edges. The first weight matrix has no ReLU before it, so it remains a linear projection that forms mixtures of the inputs, with one straight-line edge per weight. The rewrite only regroups the same arithmetic, so it is exact.

Pruning (Section~\ref{sec:method}) is applied to single weights, and the remaining steps apply unchanged with three additions: $\mathrm{relu}$ is added to the library; fidelity is measured against the pruned MLP; and a projection node that reads a single input adds no edge, since its scale is absorbed into the curve that follows. After the rewrite, every first-layer edge is a straight line and every later edge a single scaled ReLU. Both are library functions, so the description is almost exact, and the indices of an MLP as given measure what remains: how many edges a reader must combine ($n$) and how many act on mixed inputs ($S$). The MLP as given is the network we score and compare. Units that read the same input direction can optionally be merged into shared curves, which gives a shorter description of the same network; Appendix~\ref{app:mlp-grouping} describes this grouping step, illustrates it and reports its effect.

\subsection{Results}

\begin{table}[t]
\centering
\small
\setlength{\tabcolsep}{2.6pt}
\begin{tabular*}{\textwidth}{@{\extracolsep{\fill}}lcccccc@{}}
\toprule
& & \multicolumn{3}{c}{MLP as given (median)} & \multicolumn{2}{c}{Best $\KIn$} \\
\cmidrule(lr){3-5}\cmidrule(l){6-7}
Law & Acc. & $n$ & $\KIe$ & $\KIn$ & MLP & KAN \\
\midrule
\net{A} & 6 & 13 & .849 & .443 & .667 & .833 \\
\net{E} & 6 & 18 & .748 & .236 & .327 & .512 \\
\net{G} & 6 & 30.5 & .667 & .156 & .215 & .402 \\
\net{J} & 6 & 19.5 & .897 & .373 & .476 & .611 \\
\net{M} & 4 & 39 & .630 & .135 & .154 & .370 \\
I.18.12 & 4 & 59 & .608 & .085 & .113 & .459 \\
II.15.4 & 6 & 45 & .762 & .124 & .202 & .393 \\
II.3.24 & 6 & 30 & .696 & .184 & .272 & .511 \\
I.8.14 & 6 & 42 & .828 & .144 & .250 & .270 \\
I.13.4 & 6 & 42.5 & .857 & .173 & .270 & .433 \\
I.9.18 & 6 & 83.5 & .908 & .085 & .136 & .359 \\
Friedman \#1 & 4 & 50.5 & .854 & .160 & .162 & .482 \\
\bottomrule
\end{tabular*}
\caption{MLPs on the reader-study laws with accurate MLPs (none reached the accuracy filter on sinc or Ackley). Columns: accurate MLPs (of 6); medians of live edges and both indices over the law's accurate MLPs scored as given; and the highest $\KIn$ among the law's MLPs as given and among its KANs from the full sweep.}
\label{tab:mlp}
\end{table}

On the 14 reader-study laws, we trained ReLU MLPs with hidden layouts $[8]$, $[16]$ and $[8,8]$, each with and without an L1 penalty, on the same data and with the same accuracy filter as the KANs (Appendix~\ref{app:design}). Of 84 MLPs, 66 are accurate, on 12 laws. The rewrite is exact: the largest difference between an MLP and its rewritten form is $7\cdot10^{-14}$. All results below score MLPs as given.

\paragraph{As given, MLP edges are exact but numerous.} Every MLP is described almost exactly (median $F=1.00$, minimum 0.997), because each of its edges is a line or a single ReLU, so its indices are set by its size and its mixing (Table~\ref{tab:mlp}). Over the 66 MLPs, the median has 38.5 edges, $S=0.77$, $\KIe=0.77$ and $\KIn=0.155$. Depth costs most: the median $\KIn$ is 0.248 at width 8, 0.158 at width 16 and 0.107 at $[8,8]$. The L1 penalty, which removes weights, raises the median $\KIn$ from 0.139 to 0.160 and $\KIe$ from 0.762 to 0.778.

\paragraph{KANs reach higher network-level scores.} The best KAN outscores the best MLP on $\KIn$ in all 12 laws, by a median factor of 1.9, for example on \net{M} (0.37 against 0.15), I.18.12 (0.46 against 0.11) and I.9.18 (0.36 against 0.14). The gap is smallest on I.8.14 (0.27 against 0.25), \net{A} and \net{J}. Typical networks of equal width are closer: at widths $[8]$, $[16]$ and $[8,8]$, KANs and MLPs have the same median $S$ (0.77) and similar $\KIn$ (0.144 against 0.155). At the edge level, MLPs score higher (median $\KIe$ 0.77 against 0.67), entirely through fidelity: the library describes an MLP's lines and single ReLUs exactly, and a KAN's learned splines approximately ($F=0.91$). An MLP's cost lies in the number of its parts, not in their form: a KAN can express a law in a few curved edges, which an MLP must build from many hinges. These results characterize the trained models in this study rather than an intrinsic advantage of KANs over MLPs: the comparison uses 54 KAN settings against six MLP settings per law, and the scores depend on the chosen function library.

\section{Conclusion}

\KIt{} provides two quantitative proxies for a trained KAN's simulatability without requiring a reference formula: one characterizes edge-level descriptions, while the other incorporates network size. Across 40 laws, equally accurate networks exhibit substantial variation in both indices, indicating that predictive accuracy alone does not determine our operational measure of simulatability. Both indices are also moderately associated with how accurately a language-model reader estimates outputs from network plots, supporting their use as proxies for simulatability.

The indices depend on the chosen function library and calibration constants; consequently, scores should be compared under consistent task and evaluation settings. Descriptions are built edge by edge without joint refitting, so low fidelity indicates that the constructed description is inaccurate, not that no faithful symbolic description exists. The reader study uses a language model rather than human participants; evaluating agreement with human judgments and calibrating $k$ accordingly remain directions for future work.

\bibliography{refs}
\bibliographystyle{tmlr}

\appendix

\section{Design Choices and Training Details}
\label{app:design}

\paragraph{Requirements.} Our design prioritizes faithfulness to the original network, evaluates the specific edge descriptions constructed by the method, requires only the network and its inputs, and ensures deterministic scoring.

\paragraph{Pruning.} If no threshold satisfies the accuracy criterion, we score the unpruned network and flag the result. Both $S$ and the size factor are averages or counts over live edges, so without pruning they would partially reflect the architecture width selected before training. The ratio of standard deviations characterizes an edge's variation on observed inputs; because it does not account for cancellation, it tends to retain rather than remove potentially redundant edges. The mean is the least-squares optimal constant replacement. The tolerance of 0.01 is consistent with the accuracy criterion allowing 1\% of unexplained output variance; the grid is geometric because importances span orders of magnitude. About 70\% of trained edges survive pruning, and pruned size tracks trained size (within-law Spearman $+0.96$).

\paragraph{Library.} The affine wrapper $c\,g(au+b)+d$ introduces only scaling and translation and is consistent with existing KAN symbolic tools. Restricting each edge to one library function avoids concealing multiple computational steps within a single description; composition remains represented by the network layers. Since each edge takes its best fit, an excessively broad library would weaken the interpretability of high fidelity, so library membership encodes an assumption about which functions readers can recognize from plots. We therefore use the elementary functions of school mathematics, a subset of the symbolic library of pykan \citep{liu2025kan} that omits higher powers and less familiar functions such as inverse trigonometric and hyperbolic ones; under the affine wrapper, $\tanh$ also covers the logistic sigmoid and $\sin$ covers the cosine. The library is small enough that each description is a familiar curve and broad enough that every law in our study except the arctangent in Friedman \#3 can be written exactly by composing its functions across layers. We exclude cubic and general power functions because their shapes are partially captured by other library entries. The exact membership has limited influence on rankings: removing any single function or adding $z^3$ keeps the median within-law correlation with the default ranking at or above 0.982 at the network level and 0.984 at the edge level (Section~\ref{sec:sens}), although laws whose edges rely on the removed function are affected more (lowest 0.79, for Friedman \#2 at the edge level without $\tanh$). The library does change the values of the indices, which is why scores should be compared under the same library.

\paragraph{Edge fit.} The least-squares objective is consistent with the RMS-based fidelity measure. Variable projection leaves only $(a,b)$ to search; the 50 starts (5 scales, 2 signs, 5 offsets relative to the input range) are fixed to ensure deterministic scoring, and optimization uses at most 500 inputs sampled at evenly spaced positions after sorting, whereas error evaluation uses all of $X$. The tie tolerance $10^{-3}$ corresponds to differences that are difficult to discern visually in an edge plot and keeps a nearly straight edge from being described by a stretched curve, which would otherwise cause it to be classified as nonlinear. No joint refit is done, so every description matches the edge a reader can inspect and errors on individual edges cannot be concealed by compensating adjustments elsewhere.

\paragraph{Fidelity.} Measuring fidelity at the network output captures the effect of accumulated edge-approximation errors on the final prediction. $1-\mathrm{NRMSE}$ is preferred over $R^2 = 1-\mathrm{NRMSE}^2$, which is less sensitive to moderate errors: a description that misses by 30\% of the output's spread has $R^2=0.91$ but $F=0.70$. Clipping at zero assigns the same fidelity to descriptions whose errors are at least as large as those of a constant-mean predictor.

\paragraph{Separability and indices.} We count original inputs rather than immediate parent nodes because different parents may depend on the same input, and $m_e-1$ is zero for a single input and grows linearly. The normalization by $d-1$ follows from the range of $m_e-1$, which runs from 0 (one input) to $d-1$ (every input the output depends on); dividing by this maximum is the only linear scaling that fixes both endpoints at 0 and 1 for all $d$. Without normalization, $\mu_e$ could exceed 1 and $S$ could become negative, and laws with more inputs would be penalized for their dimensionality alone. Dividing by $d$ instead would give a fully mixing edge a penalty of $(d-1)/d$, which is $1/2$ at $d=2$ but $8/9$ at $d=9$, so the same structure would be scored differently across laws. We use the output's dependence set rather than the nominal number of inputs so that inputs a pruned network ignores do not dilute the penalty. No separate depth term is included because the dependence sets already capture input mixing propagated through deeper layers. $S$ is an average, so it does not grow with size; the size factor $k/(k+n)$ needs no maximum size and is never zero, so large faithful networks stay ordered. Under an average instead of a product, a useless description ($F=0$) could still score well; the product gives 0. The default $k=10$ is a design choice; Section~\ref{sec:sens} evaluates its sensitivity.

\paragraph{Training.} Hidden layouts are none (no hidden layer), $[2]$, $[4]$, $[8]$, $[16]$, $[3,3]$, $[8,8]$, $[4,4,4]$, $[8,8,8]$, where $[4,4]$ denotes two hidden layers of four nodes. For each law, we sample 2{,}000 training inputs (5{,}000 for complex functions), 1{,}000 test inputs and 5{,}000 evaluation inputs. Every law yields at least five accurate networks, and 37 laws yield at least 36. We optimize the standardized target using Adam for 3{,}000 steps (5{,}000 for complex functions), with an initial learning rate of 0.01 decaying to 5\% of its initial value and five grid adaptations during the first half of training. We then perform up to 500 L-BFGS iterations, retaining the result only when the loss decreases. Grid sizes are 3, 5 and 10 (5, 10 and 20 for complex functions), and sparsity weights 0 and $10^{-3}$. The seed-stability study retrains layouts $[2]$, $[4]$, $[8]$, $[3,3]$ and $[4,4,4]$ with grids 5 and 10 and no sparsity under seeds 1--4.

\paragraph{MLPs.} We train six MLPs per reader-study law (84 in total), with hidden layouts $[8]$, $[16]$ and $[8,8]$, each with and without an L1 penalty of $10^{-4}$ on the weights, on the same data and with the same accuracy filter as the KANs. Training uses full-batch Adam on standardized inputs and target, with the standardization folded back into the weights, and the same L-BFGS finish as the KANs. Pruning removes single weights by the attribution of Section~\ref{sec:method}. For grouping, the absolute cosine permits either orientation of the same direction, units are merged greedily in order of importance, and the selected $\varepsilon$ has a median of 0.02, with every grouped network matching its pruned MLP at $R^2\geq 0.990$; a median of 16 units merges into 9 curves. Fidelity is measured against the pruned MLP rather than the target law, so for grouped networks it includes the error introduced by grouping. With the L1 penalty, the grouped median $\KIn$ rises from 0.157 to 0.201 and $\KIe$ from 0.643 to 0.706.

\section{Proofs}
\label{app:proofs}

Let $\sigma = \std_X(N)$.

\begin{proposition}\label{prop:main}
For any library and $k>0$: (i) $0 \leq \KIn \leq \KIe \leq \min(F,S) \leq 1$ and $\KIn \leq k/(k+n)$. (ii) $\KIn(a) > \KIn(b)$ iff $F_aS_a/(F_bS_b) > (k+n_a)/(k+n_b)$, so an edge that leaves $F$ and $S$ unchanged multiplies $\KIn$ by $(k+n)/(k+n+1)$. (iii) Replacing every live edge $\phi$ by $r\geq 2$ parallel copies $\phi/r$, scored without pruning again, leaves the computed function, $F$, $S$ and $\KIe$ unchanged and lowers $\KIn$, provided no copy falls below the constant-edge threshold of Step~2.
\end{proposition}
\begin{proof}
(i) $F,S\in[0,1]$, so $F\cdot S$ is at most either factor; the size factor lies in $(0,1]$ and is at most $k/(k+n)$ times $F\cdot S\le 1$. (ii) Divide the two indices. (iii) Without re-pruning, all $rn$ copies are live, and by assumption none is classified as constant. Each copy is $\phi$ scaled by $1/r$; the family $c\,g(au+b)+d$ is closed under scaling and the search over $(a,b)$ does not depend on the scale of $v$, so each copy's description is the original one scaled by $1/r$ and $F$ is unchanged. Dependence sets are unchanged, so each copy has the mixing of its original and the average over $rn$ edges equals the average over $n$; the size factor falls from $k/(k+n)$ to $k/(k+rn)$.
\end{proof}
Thus, network size imposes an upper bound on $\KIn$; adding an edge increases the score only if $F\cdot S$ increases by a factor exceeding $1+1/(k+n)$, while parallel edge replication leaves $\KIe$ unchanged.

\paragraph{Fidelity lower bound.} Let $N$ have layers $\ell=1,\dots,L$, let $\phi^\ell_{ij}$ be the edge from node $i$ of layer $\ell-1$ to node $j$ of layer $\ell$, and $\hat\phi^\ell_{ij}$ its description. Assume all intermediate values of $N$ and $\Nh$ on $X$ lie in an interval $D$ on which $\phi^\ell_{ij}$ has Lipschitz constant $\Lambda^\ell_{ij}$ (collected in a matrix $\Lambda^\ell$), and let $\delta^\ell_{ij} = \sup_{u\in D}|\hat\phi^\ell_{ij}(u)-\phi^\ell_{ij}(u)|$. Let $e^\ell_j$ be the largest absolute difference over $X$ between node $j$ of layer $\ell$ in $\Nh$ and in $N$, with $e^0 = 0$.
\begin{proposition}\label{prop:bound}
Componentwise, $e^\ell \leq \Lambda^\ell e^{\ell-1} + d^\ell$ with $d^\ell_j = \sum_i \delta^\ell_{ij}$. Hence
\[
e^L \leq \sum_{m=1}^{L} \Big(\prod_{\ell=L}^{m+1}\Lambda^\ell\Big) d^m
\quad\text{and}\quad F \geq 1 - \frac{e^L}{\sigma}.
\]
\end{proposition}
\begin{proof}
For one edge, with $h$ and $\hat h$ the source node's values in $N$ and $\Nh$, $|\hat\phi(\hat h)-\phi(h)| \leq |\hat\phi(\hat h)-\phi(\hat h)| + |\phi(\hat h)-\phi(h)| \leq \delta + \Lambda|\hat h-h|$. Biases cancel, so summing over incoming edges gives the recursion, and unrolling it from $e^0=0$ gives the sum. $\RMS_X(\Nh-N)\leq e^L$, and dividing by $\sigma$ gives the bound on $F$.
\end{proof}
The bound distinguishes edge-description error ($d$) from its amplification by subsequent layers ($\Lambda$). Estimated from each edge's maximum description error and Lipschitz constant on a dense grid, the bound held for all 1{,}812 accurate networks; it is informative ($F>0$) on 36\% of the networks for the controlled laws and the AI Feynman laws with two or three inputs, 12\% for the other AI Feynman laws and 7\% for the complex functions, reflecting the accumulation of Lipschitz factors across layers.

\begin{proposition}[What $F$ certifies]\label{prop:best}
Let $\mathcal{A}$ be the networks with the graph and biases of $N$ whose edges lie in library families. If $F>0$, then $\inf_{g\in\mathcal{A}} \RMS_X(g-N)/\sigma \leq 1-F$.
\end{proposition}
\begin{proof}
$\Nh \in \mathcal{A}$, and its relative error is $1-F$ by Eq.~\eqref{eq:F}.
\end{proof}
The converse does not hold: $\Nh$ is built edge by edge without joint refitting, so a low $F$ does not establish the absence of a faithful description.

\section{Grouping MLP Neurons}
\label{app:mlp-grouping}

This appendix describes the optional grouping step mentioned in Section~\ref{sec:mlp}, reports its effect on the trained MLPs, and illustrates it on two examples.

\paragraph{Grouping.} Many units may read the same quantity up to scale and sign. Grouping is applied to each hidden layer separately: units whose incoming weight vectors are parallel or anti-parallel ($|\cos|\geq 1-\varepsilon$) are merged into one node $p$, and the edge leaving it carries their ReLUs added together,
\[
\psi(p) = \sum_j r_j\,\mathrm{relu}(\alpha_j p + \beta_j),
\]
where $\alpha_j$ is each unit's scale and sign relative to the group and $r_j$ its weight to the next node. Units are grouped greedily in order of importance, so the result is deterministic, and $\varepsilon$ is the largest value on a grid from 0 to 0.1 whose grouped network still matches the pruned MLP with $R^2\geq 0.99$; at $\varepsilon=0$ grouping is exact. Its only approximation replaces each member's weight vector by its projection onto the group's direction. The result is still a KAN: a one-hidden-layer MLP becomes a KAN with straight lines in its first layer and piecewise-linear curves, degree-1 splines with one knot per merged unit, in its second.

\paragraph{Effect on the trained MLPs.} Over the 66 accurate MLPs of Section~\ref{sec:mlp}, grouping reduces the edge count in 49 (median 38.5 to 29) and raises $\KIn$ in 36, from a median of 0.155 to 0.173. Its cost is fidelity: median $F$ falls from 1.00 to 0.96 and $\KIe$ from 0.77 to 0.68, while $S$ barely changes. Merging is common on two-input laws, where a median 79\% of first-layer units join a group, and rare on several AI Feynman laws with three or more inputs (0--6\%). Where grouping costs much fidelity, it lowers $\KIn$: on \net{J}, the best grouped MLP scores 0.466 against 0.476 as given. With or without grouping, the best KAN scores higher in all 12 laws (best grouped $\KIn$ per law: \net{A} 0.708, \net{E} 0.487, \net{G} 0.339, \net{J} 0.466, \net{M} 0.133, I.18.12 0.118, II.15.4 0.202, II.3.24 0.278, I.8.14 0.250, I.13.4 0.299, I.9.18 0.136, Friedman \#1 0.240).

\begin{figure}[t]
\centering
\includegraphics[width=\textwidth]{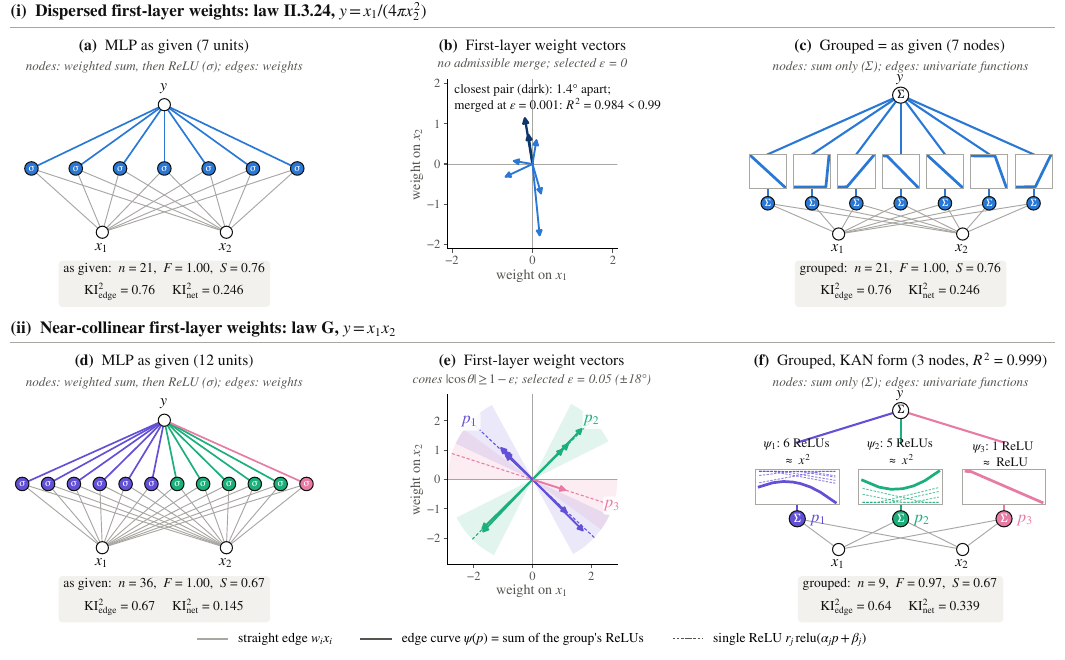}
\caption{Scoring an MLP as given, and the optional grouping step, on two accurate one-hidden-layer ReLU MLPs. (i) Law II.3.24, width 8 (7 units after pruning): the first-layer weights are dispersed, no merge keeps $R^2\geq 0.99$, and the MLP is scored as given. (ii) Law \net{G}, width 16 (12 units): the first-layer weights lie near two directions and merge into three projections. (a, d) The MLP as given: nodes compute a weighted sum and a ReLU ($\sigma$), and edges carry weights. (b, e) First-layer weight vectors; cones mark $|\cos\theta|\geq 1-\varepsilon$ at the selected $\varepsilon$. (c, f) The grouped network in KAN form: nodes only add ($\Sigma$), edges are univariate functions, and each curve $\psi$ is drawn on its edge with its single ReLUs dashed. Boxes give $n$, $F$, $S$ and both indices; those under (a, d) are the scores of the MLPs as given, computed on their exact rewrites.}
\label{fig:mlp}
\end{figure}

\paragraph{Two examples.} Figure~\ref{fig:mlp} illustrates grouping on two accurate one-hidden-layer ReLU MLPs with two inputs, so that only first-layer weight vectors are compared. It shows one MLP per row, read from left to right.

\paragraph{Reading the figure.} Panels (a) and (d) show each MLP as given. Each hidden node computes a weighted sum of the inputs and applies a ReLU, and each edge carries one weight. The box below gives the indices of the exact rewrite of Section~\ref{sec:mlp}, in which each unit's ReLU sits on its outgoing edge; this is the MLP's score. Panels (b) and (e) plot each unit's incoming weight vector $(w_1, w_2)$ as an arrow. Its direction is the combination of inputs the unit responds to: moving the input perpendicular to it leaves the unit unchanged. Shaded cones mark $|\cos\theta|\geq 1-\varepsilon$ around each group's direction, in both orientations, at the selected $\varepsilon$; units inside one cone read the same projection $p$ up to scale and sign. Panels (c) and (f) show the grouped network in KAN form: nodes only add, straight edges lead from the inputs to each projection $p_k$, and from each $p_k$ to the output the curve $\psi_k$ is drawn on its edge, with its single ReLUs dashed and the library's best fit named above it. The box gives the indices of this network, with fidelity measured against the MLP.

\paragraph{Dispersed weights (row i).} The seven units of the MLP for law II.3.24 point in seven different directions. Even the closest pair, $1.4^\circ$ apart, cannot be merged: grouping it, at $\varepsilon=0.001$, lowers $R^2$ against the MLP to 0.984, below the threshold of 0.99. The selection therefore returns $\varepsilon=0$, every curve $\psi$ remains a single ReLU, and the grouped network coincides with the MLP as given ($n=21$, $F=1.00$, $S=0.76$, $\KIe=0.76$, $\KIn=0.246$). The MLP is scored as it is. This outcome is typical of MLPs on AI Feynman laws with three or more inputs, several of which see only 0--6\% of their first-layer units join a group (see above).

\paragraph{Near-collinear weights (row ii).} The twelve units of the MLP for law \net{G} point within a few degrees of $x_1+x_2$ or $x_1-x_2$, plus one unit off both axes. At the selected $\varepsilon=0.05$, about $\pm18^\circ$, they form three groups, and the grouped network matches the MLP with $R^2=0.999$. Two of its curves are parabolas, upward on $x_1+x_2$ and downward on $x_1-x_2$, each built from five or six ReLUs, so the network computes $x_1x_2=\tfrac14\big[(x_1+x_2)^2-(x_1-x_2)^2\big]$; the third curve, a single ReLU, cancels the linear terms the parabolas leave. This is the same construction that the minimal KAN for law \net{G} uses (Table~\ref{tab:controlled}), now recovered from an MLP.

\paragraph{What changes and what does not.} Grouping lowers the edge count from 36 to 9, so $\KIn$ rises from 0.145 to 0.339. $\KIe$ falls slightly, from 0.67 to 0.64: replacing each member's weight vector by its projection onto the group's direction costs some fidelity ($F=0.97$), and separability is unchanged ($S=0.67$), because the two parabolas still read mixtures of both inputs. Grouping therefore makes the network shorter to read, not its parts simpler. Where units do not align, as in row (i), it changes nothing, so the score of an MLP as given is never replaced by a description that is not faithful to it.

\section{A Sample Reader Prompt}
\label{app:prompt}

Every prompt of the reader study (Section~\ref{sec:reader}) has the same form: one image of the pruned network and one text, sent as a single message in a fresh conversation, with the system prompt ``You are a helpful assistant.'' and no tools. Only the input region, the node names, the image and the six input points change from network to network. The sample below is one of the 168 prompts: a network for law \net{E} with one hidden layer of two nodes and 6 edges after pruning. The reader's six values are compared with the network's own outputs at these points.

\begin{figure}[H]
\centering
\includegraphics[width=0.5\textwidth]{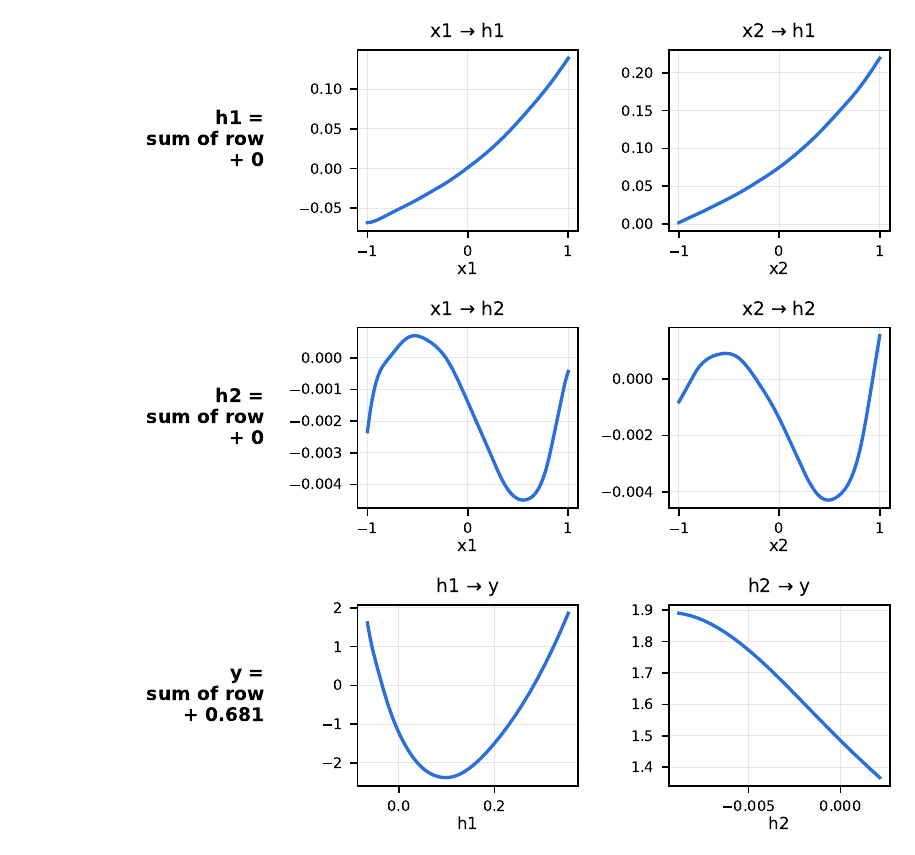}
\caption{The image sent with the sample prompt. Each row is one node and each panel one incoming edge, plotted over the range its input takes; the row label gives the node's constant (here 0, 0 and 0.681).}
\label{fig:prompt}
\end{figure}

\paragraph{Text.} The text sent with the image of Figure~\ref{fig:prompt}, line breaks added for display:
{\footnotesize
\begin{verbatim}
You are given a trained Kolmogorov-Arnold network (KAN) that computes y
from the inputs x1, x2. The attached image shows the network: each row is
one node (h1, h2, y), and each panel in a row is one edge into that node,
plotting the function the edge applies to its input (x-axis: the input
node's value over the range it takes on the input region; y-axis: the
edge's output). A node's value is the sum of the panels in its row plus
the constant given in the row's label. Edges that the network does not
use are not shown.

Input region: x1 in [-1, 1], x2 in [-1, 1]

Task: compute the network's output y at each of the 6 inputs below by
following it through the plots: read each edge's output off its panel,
add up each row plus its constant, and pass the node values on to the
rows that use them. Work from the plots only and estimate every value as
precisely as you can.

1. x1 = 0.8861, x2 = 0.02266
2. x1 = 0.9525, x2 = -0.8383
3. x1 = 0.2147, x2 = -0.247
4. x1 = 0.6038, x2 = -0.6509
5. x1 = 0.7433, x2 = 0.08788
6. x1 = 0.8044, x2 = -0.04569

End your answer with exactly these 6 lines, one number on each:
Y1: <y at input 1>
Y2: <y at input 2>
Y3: <y at input 3>
Y4: <y at input 4>
Y5: <y at input 5>
Y6: <y at input 6>
\end{verbatim}
}

\section{Additional Results}
\label{app:additional}

This appendix provides per-law results supplementing Section~\ref{sec:exp}.

\paragraph{Laws.} Table~\ref{tab:laws} lists the 40 laws with their inputs and input ranges. The controlled laws were designed in four groups, each isolating one property of the indices (Section~\ref{sec:controlled}). The AI Feynman laws comprise 12 equations with two or three inputs, the four lowest-numbered equations with 4 or 5 inputs and with 6 to 9 inputs, and the first three bonus equations. The complex functions introduce interactions alongside additive components (Friedman \#1), nested quotients over very different input scales (Friedman \#2 and \#3), oscillation (Ackley), radial structure (sinc) and a five-input rational function (Vladislavleva-4). The 14 reader-study laws comprise five controlled laws covering all four structures (\net{A}, \net{E}, \net{G}, \net{M}, \net{J}), six AI Feynman laws covering every band from 2 to 9 inputs, and three complex functions.

\paragraph{Per-law results of the sweep.} Table~\ref{tab:perlaw} gives, for every law, the accurate networks among the 54 settings and the distribution of their scores. Every law keeps at least 5 accurate networks and 37 keep at least 36; the fewest are Friedman \#3 (5), Friedman \#2 (23) and Bonus 2 (31). The variation at fixed accuracy reported in Section~\ref{sec:spread} is evident across individual laws: the range of $\KIe$ exceeds 0.5 in 36 of the 40 laws, and the range of $\KIn$ exceeds 0.3 in 36. Median scores also reflect differences in how accurately each law's learned representations can be described. The highest median $\KIe$ values occur for I.9.18, \net{A}, Friedman \#1, \net{L} and I.10.7 (0.76--0.80), whose networks mostly read single inputs or combine inputs with straight lines before a nonlinear edge (median $S$ 0.77--0.90). The lowest values occur for Ackley (0.10), sinc (0.19), the products \net{M} and \net{G} (0.30 and 0.34) and Bonus 2 (0.34). Median fidelity is at least 0.90 for 22 laws and at least 0.85 for 28; it is lowest for Ackley (0.38), sinc (0.58), \net{K} (0.61), Bonus 2 (0.62) and \net{J} (0.67), laws whose curves lie far from the library. Median separability is lowest for sinc (0.33), \net{G} (0.42), I.6.2 (0.43), Ackley (0.46) and I.8.14 (0.49), laws whose structure combines inputs inside a nonlinear function (a radius, a product, a ratio or a distance).

\paragraph{Seed stability per law.} The last two columns of Table~\ref{tab:perlaw} give the median correlation between the scores of the ten seed-study settings under two seeds. The correlation is positive for every law with a sufficient number of accurate networks, at least 0.73 at the network level for 35 of 39 laws, and at least 0.70 at the edge level for 28. Agreement is weakest for Bonus 2 ($+0.08$ at the network level), Vladislavleva-4 ($+0.54$), Ackley ($+0.57$) and I.32.17 ($+0.69$). Bonus 2 and Ackley also have among the fewest accurate networks and the lowest fidelity of all laws, suggesting that different initializations produce edge functions with varying description fidelity; at the edge level, the more stable separability keeps Bonus 2 at $+0.73$.

\paragraph{Sensitivity per law.} Table~\ref{tab:sens} gives, for each law, the median and lowest correlation over the 20 variants of Section~\ref{sec:sens} (16 at the edge level, where $k$ has no effect). The median is at least 0.996 at the network level for 39 laws and at least 0.984 at the edge level for all 40. The lowest value comes from the largest tie tolerance, $0.05$, in 25 laws at the network level and 34 at the edge level: a fifty-fold increase in tie tolerance can cause a nonlinear curve to be classified as linear, which changes $S$. At the network level, $k=40$ gives the lowest value in eight AI Feynman laws, but never below 0.977. Removing a library function has the largest effect when learned edges rely on that function: $\sin$ for \net{C} and \net{J}, the Gaussian for \net{D} and I.8.14, $\tanh$ for I.6.2 and Friedman \#2, and $1/x$ for Friedman \#3 and Vladislavleva-4. The lowest value at the network level is at least 0.95 for 30 laws, and the overall minimum, 0.70 for Friedman \#3 at $k=20$, is based on only five networks. The fidelity bound of Proposition~\ref{prop:bound} held on every network. It is informative ($F>0$) mainly for laws whose networks are shallow and nearly additive, up to 87\% of networks for III.4.33, 85\% for I.10.7 and 80\% for \net{A}, and on no network for 11 laws, among them the product \net{M} and deep compositions, because it multiplies Lipschitz constants across layers.

\paragraph{Reader study per law.} Table~\ref{tab:readerlaw} gives, for each reader-study law, the range of live edges among its 12 networks and the correlation of the reader's score with each index and term. $\KIe$ is positive in 13 of the 14 laws and $\KIn$ in 12; for sinc, every measure is near zero. The individual terms help explain differences in the associations between each index and reader performance. Separability tracks the reader most closely where networks differ mainly in how much they mix (Friedman \#1 $+0.74$, \net{M} $+0.70$, I.13.4 $+0.70$, I.9.18 $+0.68$, \net{J} $+0.60$, II.15.4 $+0.59$), and $\KIe$ tends to correlate strongly in these cases. The correlation with fidelity is negative for \net{M} ($-0.28$) and I.18.12 ($-0.27$), where the smaller networks were the less faithful ones; there, $\KIn$ gains or loses through its size factor, positively in I.18.12 ($+0.71$) and negatively in \net{M} ($-0.16$). Where neither term alone tracks the reader (\net{G}, I.8.14), $\KIn$ still correlates at $+0.50$ and $+0.41$, consistent with increasing reader error as the number of evaluated edges grows.

\begin{table}[t]
\centering
\small
\setlength{\tabcolsep}{4pt}
\begin{tabular*}{\textwidth}{@{\extracolsep{\fill}}llp{6.6cm}cp{3.9cm}c@{}}
\toprule
Label & Group & Law & $d$ & Input ranges & Reader \\
\midrule
\net{A} & C & $x_1^2+3x_2$ & 2 & $[-1, 1]$ & \checkmark \\
\net{C} & C & $x_1^2+\sin\pi x_2$ & 2 & $[-1, 1]$ &  \\
\net{D} & C & $\sin\pi x_1+e^{x_2}$ & 2 & $[-1, 1]$ &  \\
\net{E} & C & $(x_1+x_2)^2$ & 2 & $[-1, 1]$ & \checkmark \\
\net{G} & C & $x_1x_2$ & 2 & $[-1, 1]$ & \checkmark \\
\net{H} & C & $\exp(\sin\pi x_1+x_2^2)$ & 2 & $[-1, 1]$ &  \\
\net{I} & C & $x_1\sin 3x_1+x_2^2$ & 2 & $[-1, 1]$ &  \\
\net{J} & C & $\sin 5x_1^2+x_2$ & 2 & $[-1, 1]$ & \checkmark \\
\net{K} & C & $e^{-x_1^2}\cos 6x_1+|x_2|$ & 2 & $[-1, 1]$ &  \\
\net{L} & C & $x_1^3-x_1+x_2$ & 2 & $[-1, 1]$ &  \\
\net{M} & C & $\sin(\pi x_1)\,e^{x_2}$ & 2 & $[-1, 1]$ & \checkmark \\
I.12.1 & F & $x_1x_2$ & 2 & $[1, 5]$ &  \\
I.14.4 & F & $\tfrac12 x_1x_2^2$ & 2 & $[1, 5]$ &  \\
I.25.13 & F & $x_1/x_2$ & 2 & $[1, 5]$ &  \\
II.3.24 & F & $x_1/(4\pi x_2^2)$ & 2 & $[1, 5]$ & \checkmark \\
I.6.2 & F & $e^{-(x_1/x_2)^2/2}/(\sqrt{2\pi}\,x_2)$ & 2 & $[1, 3]$ &  \\
II.11.28 & F & $1+\frac{x_1x_2}{1-x_1x_2/3}$ & 2 & $[0, 1]$ &  \\
III.4.33 & F & $x_1/(e^{x_1/x_2}-1)$ & 2 & $[1, 5]$ &  \\
I.10.7 & F & $x_1/\sqrt{1-x_2^2/x_3^2}$ & 3 & $[1, 5], [1, 2], [3, 10]$ &  \\
I.18.12 & F & $x_1x_2\sin x_3$ & 3 & $[1, 5], [1, 5], [0, 3]$ & \checkmark \\
II.15.4 & F & $-x_1x_2\cos x_3$ & 3 & $[1, 5], [1, 5], [0, 3]$ & \checkmark \\
I.27.6 & F & $1/(1/x_1+x_2/x_3)$ & 3 & $[1, 5]$ &  \\
I.47.23 & F & $\sqrt{x_1x_2/x_3}$ & 3 & $[1, 5]$ &  \\
I.8.14 & F & $\sqrt{(x_2-x_1)^2+(x_4-x_3)^2}$ & 4 & $[1, 5]$ & \checkmark \\
I.13.4 & F & $\tfrac12 x_1(x_2^2+x_3^2+x_4^2)$ & 4 & $[1, 5]$ & \checkmark \\
I.12.2 & F & $\frac{x_1x_2x_4}{4\pi x_3x_4^3}$ & 4 & $[1, 5]$ &  \\
I.12.11 & F & $x_1(x_2+x_3x_4\sin x_5)$ & 5 & $[1, 5]$ &  \\
I.9.18 & F & $\frac{x_3x_1x_2}{(x_5-x_4)^2+(x_7-x_6)^2+(x_9-x_8)^2}$ & 9 & $x_1,x_2,x_3,x_5,x_7,x_9\in[1, 2]$; $x_4,x_6,x_8\in[3, 4]$ & \checkmark \\
I.11.19 & F & $x_1x_4+x_2x_5+x_3x_6$ & 6 & $[1, 5]$ &  \\
I.32.17 & F & $\tfrac12 x_1x_2x_3^2\cdot\tfrac{8\pi x_4^2}{3}\cdot\frac{x_5^4}{(x_5^2-x_6^2)^2}$ & 6 & $x_1,\ldots,x_5\in[1, 2]$; $x_6\in[3, 5]$ &  \\
I.40.1 & F & $x_1e^{-x_2x_5x_3/(x_6x_4)}$ & 6 & $[1, 5]$ &  \\
Bonus 1 & F & $\Big(\frac{x_1x_2x_3x_4x_5}{4x_6\sin^2(x_7/2)}\Big)^2$ & 7 & $x_1,\ldots,x_5\in[1, 2]$; $x_6, x_7\in[1, 3]$ &  \\
Bonus 2 & F & $\frac{x_1x_2}{x_3^2}\Big(1+\sqrt{1+\frac{2x_4x_3^2}{x_1x_2^2}}\cos(x_5-x_6)\Big)$ & 6 & $x_1,\ldots,x_4\in[1, 3]$; $x_5, x_6\in[0, 6]$ &  \\
Bonus 3 & F & $\frac{x_1(1-x_2^2)}{1+x_2\cos(x_3-x_4)}$ & 4 & $[1, 3], [2, 4], [4, 5], [4, 5]$ &  \\
Friedman \#1 & X & $10\sin(\pi x_1x_2)+20(x_3-0.5)^2+10x_4+5x_5$ & 5 & $[0, 1]$ & \checkmark \\
Ackley & X & $-20e^{-0.2\sqrt{(x_1^2+x_2^2)/2}}-e^{(\cos 2\pi x_1+\cos 2\pi x_2)/2}+20+e$ & 2 & $[-2, 2]$ & \checkmark \\
Sinc & X & $\sin(6r)/(6r),\ r=\sqrt{x_1^2+x_2^2}$ & 2 & $[-1, 1]$ & \checkmark \\
Friedman \#2 & X & $\sqrt{x_1^2+(x_2x_3-1/(x_2x_4))^2}$ & 4 & $[0, 100]$, $[40\pi, 560\pi]$, $[0, 1]$, $[1, 11]$ &  \\
Friedman \#3 & X & $\arctan\big((x_2x_3-1/(x_2x_4))/x_1\big)$ & 4 & $[0, 100]$, $[40\pi, 560\pi]$, $[0, 1]$, $[1, 11]$ &  \\
Vladislavleva-4 & X & $10/\big(5+\textstyle\sum_{i=1}^5(x_i-3)^2\big)$ & 5 & $[0.05, 6.05]$ &  \\
\bottomrule
\end{tabular*}
\caption{The 40 target laws. Groups: C, controlled (designed for this study); F, AI Feynman \citep{udrescu2020}, with variables renamed $x_1,x_2,\ldots$ and the benchmark's input ranges (Bonus 1--3 are its first three bonus equations), X complex test functions \citep{friedman1991,ackley1987,vladislavleva2009}. Columns: label, group, law, number of inputs $d$, input ranges (one interval for all inputs, or one per input), and membership in the reader study (Section~\ref{sec:reader}).}
\label{tab:laws}
\end{table}

\begin{table}[t]
\centering
\small
\setlength{\tabcolsep}{3.5pt}
\begin{tabular*}{\textwidth}{@{\extracolsep{\fill}}lcccccccccc@{}}
\toprule
& & & \multicolumn{2}{c}{$\KIn$} & \multicolumn{2}{c}{$\KIe$} & \multicolumn{2}{c}{Median} & \multicolumn{2}{c}{Seed $\rho$} \\
\cmidrule(lr){4-5}\cmidrule(lr){6-7}\cmidrule(lr){8-9}\cmidrule(lr){10-11}
Law & Accurate & Edges & Median & Range & Median & Range & $F$ & $S$ & $\KIn$ & $\KIe$ \\
\midrule
\net{A} & 54 & 2--126 & 0.298 & 0.009--0.833 & 0.794 & 0.123--1.000 & 0.980 & 0.800 & +0.80 & +0.75 \\
\net{C} & 54 & 2--125 & 0.270 & 0.009--0.833 & 0.729 & 0.111--1.000 & 0.873 & 0.830 & +0.88 & +0.69 \\
\net{D} & 54 & 2--116 & 0.223 & 0.013--0.833 & 0.706 & 0.148--1.000 & 0.946 & 0.774 & +0.90 & +0.75 \\
\net{E} & 48 & 3--126 & 0.142 & 0.000--0.512 & 0.400 & 0.000--0.668 & 0.855 & 0.583 & +0.84 & +0.71 \\
\net{G} & 46 & 6--134 & 0.120 & 0.007--0.402 & 0.338 & 0.104--0.719 & 0.884 & 0.421 & +0.82 & +0.76 \\
\net{H} & 47 & 3--140 & 0.136 & 0.006--0.509 & 0.411 & 0.088--0.824 & 0.826 & 0.667 & +0.76 & +0.72 \\
\net{I} & 53 & 2--140 & 0.197 & 0.000--0.780 & 0.429 & 0.000--0.936 & 0.738 & 0.800 & +0.73 & +0.64 \\
\net{J} & 51 & 2--128 & 0.184 & 0.000--0.611 & 0.554 & 0.000--0.978 & 0.674 & 0.800 & +0.85 & +0.51 \\
\net{K} & 48 & 2--143 & 0.138 & 0.000--0.661 & 0.393 & 0.000--0.793 & 0.606 & 0.766 & +0.80 & +0.79 \\
\net{L} & 54 & 2--125 & 0.232 & 0.000--0.808 & 0.759 & 0.000--0.970 & 0.951 & 0.819 & +0.93 & +0.84 \\
\net{M} & 48 & 6--144 & 0.111 & 0.000--0.370 & 0.304 & 0.000--0.736 & 0.839 & 0.583 & +0.81 & +0.81 \\
I.12.1 & 48 & 3--100 & 0.182 & 0.014--0.521 & 0.554 & 0.151--0.854 & 0.975 & 0.583 & +0.92 & +0.78 \\
I.14.4 & 48 & 3--101 & 0.211 & 0.014--0.525 & 0.588 & 0.158--0.834 & 0.973 & 0.625 & +0.93 & +0.74 \\
I.25.13 & 48 & 3--115 & 0.174 & 0.011--0.508 & 0.596 & 0.139--0.792 & 0.930 & 0.667 & +0.96 & +0.84 \\
II.3.24 & 48 & 3--133 & 0.149 & 0.000--0.511 & 0.510 & 0.000--0.738 & 0.869 & 0.611 & +0.88 & +0.74 \\
I.6.2 & 47 & 6--112 & 0.143 & 0.010--0.407 & 0.410 & 0.124--0.700 & 0.927 & 0.429 & +0.94 & +0.82 \\
II.11.28 & 48 & 6--108 & 0.179 & 0.011--0.411 & 0.554 & 0.128--0.753 & 0.952 & 0.611 & +0.95 & +0.67 \\
III.4.33 & 54 & 2--104 & 0.226 & 0.000--0.830 & 0.658 & 0.000--0.996 & 0.986 & 0.667 & +0.90 & +0.78 \\
I.10.7 & 54 & 1--106 & 0.232 & 0.025--0.908 & 0.755 & 0.260--0.999 & 0.982 & 0.768 & +0.82 & +0.77 \\
I.18.12 & 47 & 4--135 & 0.153 & 0.011--0.459 & 0.493 & 0.166--0.810 & 0.902 & 0.567 & +0.82 & +0.86 \\
II.15.4 & 48 & 8--130 & 0.141 & 0.013--0.393 & 0.504 & 0.178--0.772 & 0.939 & 0.656 & +0.92 & +0.85 \\
I.27.6 & 48 & 8--104 & 0.152 & 0.021--0.409 & 0.591 & 0.212--0.800 & 0.947 & 0.655 & +0.90 & +0.84 \\
I.47.23 & 48 & 4--108 & 0.160 & 0.020--0.532 & 0.683 & 0.229--0.791 & 0.962 & 0.729 & +0.86 & +0.76 \\
I.8.14 & 38 & 13--117 & 0.088 & 0.019--0.270 & 0.413 & 0.187--0.715 & 0.849 & 0.485 & +0.81 & +0.87 \\
I.13.4 & 48 & 8--105 & 0.145 & 0.027--0.433 & 0.637 & 0.274--0.851 & 0.976 & 0.686 & +0.87 & +0.85 \\
I.12.2 & 48 & 5--117 & 0.139 & 0.000--0.522 & 0.522 & 0.000--0.813 & 0.841 & 0.724 & +0.81 & +0.65 \\
I.12.11 & 43 & 12--136 & 0.104 & 0.020--0.354 & 0.512 & 0.240--0.813 & 0.865 & 0.594 & +0.90 & +0.80 \\
I.9.18 & 47 & 14--161 & 0.132 & 0.025--0.359 & 0.795 & 0.421--0.901 & 0.965 & 0.900 & +0.92 & +0.78 \\
I.11.19 & 36 & 16--132 & 0.096 & 0.026--0.340 & 0.723 & 0.362--0.927 & 0.981 & 0.748 & +0.94 & +0.66 \\
I.32.17 & 44 & 7--161 & 0.113 & 0.011--0.487 & 0.560 & 0.193--0.862 & 0.807 & 0.690 & +0.69 & +0.61 \\
I.40.1 & 48 & 13--114 & 0.145 & 0.029--0.345 & 0.686 & 0.351--0.839 & 0.909 & 0.811 & +0.81 & +0.79 \\
Bonus 1 & 44 & 11--152 & 0.087 & 0.000--0.338 & 0.506 & 0.000--0.824 & 0.775 & 0.720 & +0.78 & +0.65 \\
Bonus 2 & 31 & 23--166 & 0.038 & 0.000--0.130 & 0.341 & 0.000--0.728 & 0.624 & 0.549 & +0.08 & +0.73 \\
Bonus 3 & 44 & 10--114 & 0.148 & 0.024--0.393 & 0.604 & 0.291--0.812 & 0.958 & 0.620 & +0.92 & +0.81 \\
Friedman \#1 & 47 & 9--134 & 0.171 & 0.022--0.482 & 0.772 & 0.308--0.932 & 0.918 & 0.861 & +0.88 & +0.87 \\
Ackley & 39 & 6--148 & 0.014 & 0.000--0.249 & 0.095 & 0.000--0.471 & 0.379 & 0.457 & +0.57 & +0.51 \\
Sinc & 43 & 6--136 & 0.061 & 0.004--0.195 & 0.192 & 0.038--0.522 & 0.579 & 0.333 & +0.77 & +0.85 \\
Friedman \#2 & 23 & 5--168 & 0.226 & 0.000--0.518 & 0.661 & 0.000--0.798 & 0.879 & 0.727 & +1.00 & +0.50 \\
Friedman \#3 & 5 & 4--159 & 0.471 & 0.010--0.495 & 0.693 & 0.164--0.763 & 0.904 & 0.750 & -- & -- \\
Vladislavleva-4 & 41 & 6--146 & 0.140 & 0.018--0.516 & 0.582 & 0.067--0.889 & 0.909 & 0.625 & +0.54 & +0.62 \\
\bottomrule
\end{tabular*}
\caption{Per-law results of the 54-setting sweep (Section~\ref{sec:spread}). Columns: number of accurate networks (out of 54), range of live edge counts, medians and ranges of both indices, median fidelity and separability, and median Spearman correlation between the scores of the ten seed-study settings under two seeds (Friedman \#3 has too few accurate networks).}
\label{tab:perlaw}
\end{table}

\begin{table}[t]
\centering
\small
\setlength{\tabcolsep}{4pt}
\begin{tabular*}{\textwidth}{@{\extracolsep{\fill}}lccccc@{}}
\toprule
& \multicolumn{2}{c}{$\KIn$} & \multicolumn{2}{c}{$\KIe$} & Bound \\
\cmidrule(lr){2-3}\cmidrule(lr){4-5}
Law & Median $\rho$ & Lowest $\rho$ (variant) & Median $\rho$ & Lowest $\rho$ (variant) & informative \\
\midrule
\net{A} & 1.000 & 0.989 (tie 0.05) & 1.000 & 0.896 (tie 0.05) & 80\% \\
\net{C} & 0.999 & 0.981 (tie 0.05) & 0.999 & 0.895 (no sin) & 35\% \\
\net{D} & 0.999 & 0.964 (no Gaussian) & 0.999 & 0.915 (tie 0.05) & 61\% \\
\net{E} & 0.999 & 0.909 (tie 0.05) & 0.999 & 0.773 (tie 0.05) & 8\% \\
\net{G} & 1.000 & 0.980 (tie 0.05) & 1.000 & 0.862 (tie 0.05) & 9\% \\
\net{H} & 0.999 & 0.971 (tie 0.05) & 0.999 & 0.861 (tie 0.05) & 11\% \\
\net{I} & 0.999 & 0.954 (tie 0.05) & 0.996 & 0.870 (tie 0.05) & 11\% \\
\net{J} & 0.997 & 0.965 (no sin) & 0.998 & 0.911 (no sin) & 14\% \\
\net{K} & 0.999 & 0.977 (tie 0.05) & 0.996 & 0.920 (tie 0.05) & 4\% \\
\net{L} & 1.000 & 0.960 (tie 0.05) & 0.999 & 0.879 (tie 0.05) & 72\% \\
\net{M} & 0.998 & 0.910 (tie 0.05) & 0.998 & 0.717 (tie 0.05) & 0\% \\
I.12.1 & 1.000 & 0.990 (tie 0.05) & 1.000 & 0.928 (tie 0.05) & 71\% \\
I.14.4 & 1.000 & 0.977 (tie 0.05) & 1.000 & 0.940 (tie 0.05) & 73\% \\
I.25.13 & 1.000 & 0.986 ($k=40$) & 0.999 & 0.943 (tie 0.05) & 27\% \\
II.3.24 & 1.000 & 0.986 ($k=40$) & 1.000 & 0.930 (tie 0.05) & 6\% \\
I.6.2 & 0.999 & 0.931 (no tanh) & 0.999 & 0.909 (tie 0.05) & 26\% \\
II.11.28 & 1.000 & 0.984 (tie 0.05) & 1.000 & 0.756 (tie 0.05) & 42\% \\
III.4.33 & 0.996 & 0.977 ($k=40$) & 1.000 & 0.932 (tie 0.05) & 87\% \\
I.10.7 & 1.000 & 0.975 (tie 0.05) & 1.000 & 0.914 (tie 0.05) & 85\% \\
I.18.12 & 1.000 & 0.983 ($k=40$) & 0.999 & 0.978 (tie 0.05) & 2\% \\
II.15.4 & 1.000 & 0.980 ($k=40$) & 1.000 & 0.966 (tie 0.05) & 12\% \\
I.27.6 & 1.000 & 0.982 ($k=40$) & 1.000 & 0.909 (tie 0.05) & 19\% \\
I.47.23 & 1.000 & 0.989 (tie 0.05) & 0.999 & 0.889 (tie 0.05) & 50\% \\
I.8.14 & 1.000 & 0.933 (no Gaussian) & 0.999 & 0.900 (tie 0.05) & 0\% \\
I.13.4 & 1.000 & 0.989 ($k=40$) & 0.999 & 0.956 (tie 0.05) & 56\% \\
I.12.2 & 0.999 & 0.985 (tie 0.05) & 0.998 & 0.901 (tie 0.05) & 0\% \\
I.12.11 & 0.999 & 0.981 ($k=40$) & 1.000 & 0.960 (tie 0.05) & 0\% \\
I.9.18 & 1.000 & 0.984 (tie 0.05) & 0.999 & 0.912 (tie 0.05) & 11\% \\
I.11.19 & 1.000 & 0.987 (tie 0.05) & 1.000 & 0.916 (tie 0.05) & 50\% \\
I.32.17 & 0.999 & 0.948 (tie 0.01) & 0.999 & 0.913 (tie 0.01) & 0\% \\
I.40.1 & 1.000 & 0.993 (tie 0.05) & 1.000 & 0.941 (tie 0.05) & 0\% \\
Bonus 1 & 0.998 & 0.974 (tie 0.05) & 0.997 & 0.915 (tie 0.05) & 0\% \\
Bonus 2 & 0.997 & 0.786 (tie 0.05) & 0.998 & 0.812 (tie 0.05) & 0\% \\
Bonus 3 & 1.000 & 0.985 (tie 0.05) & 1.000 & 0.878 (tie 0.05) & 20\% \\
Friedman \#1 & 0.999 & 0.988 (tie 0.05) & 0.996 & 0.880 (tie 0.05) & 11\% \\
Ackley & 0.994 & 0.800 (tie 0.05) & 0.984 & 0.766 (tie 0.05) & 0\% \\
Sinc & 0.997 & 0.789 (tie 0.05) & 0.997 & 0.771 (tie 0.05) & 0\% \\
Friedman \#2 & 0.997 & 0.907 (no tanh) & 0.998 & 0.793 (no tanh) & 22\% \\
Friedman \#3 & 1.000 & 0.700 ($k=20$) & 1.000 & 0.900 (no $1/x$) & 0\% \\
Vladislavleva-4 & 1.000 & 0.971 (tie 0.05) & 0.999 & 0.967 (no $1/x$) & 10\% \\
\bottomrule
\end{tabular*}
\caption{Sensitivity per law (Section~\ref{sec:sens}). Each variant ($k\in\{2.5,5,20,40\}$; tie tolerance 0, $10^{-4}$, $10^{-2}$ or $5\cdot10^{-2}$; each library function removed or $z^3$ added; fidelity on fresh inputs) rescores the law's accurate networks. Columns: median and lowest, over variants, of the within-law Spearman correlation $\rho$ with the default ranking, with the variant giving the lowest; and the share of networks on which the fidelity bound of Proposition~\ref{prop:bound} is informative ($F>0$). The bound held on every network. The lowest value, 0.70 for Friedman \#3, is based on only five networks.}
\label{tab:sens}
\end{table}

\begin{table}[t]
\centering
\small
\setlength{\tabcolsep}{3pt}
\begin{tabular*}{\textwidth}{@{\extracolsep{\fill}}lccccc@{}}
\toprule
Law & Edges & $\KIn$ & $\KIe$ & $F$ & $S$ \\
\midrule
\net{A} & 2--37 & +0.36 & +0.40 & +0.45 & +0.18 \\
\net{E} & 3--39 & +0.74 & +0.41 & +0.06 & +0.31 \\
\net{G} & 6--37 & +0.50 & +0.12 & +0.24 & +0.02 \\
\net{J} & 2--33 & +0.69 & +0.71 & +0.62 & +0.60 \\
\net{M} & 6--38 & $-$0.16 & +0.22 & $-$0.28 & +0.70 \\
I.18.12 & 4--36 & +0.71 & +0.35 & $-$0.27 & +0.19 \\
II.15.4 & 8--40 & +0.36 & +0.48 & +0.14 & +0.59 \\
II.3.24 & 3--39 & +0.48 & +0.46 & +0.50 & +0.32 \\
I.8.14 & 13--37 & +0.41 & +0.24 & +0.15 & +0.06 \\
I.13.4 & 8--40 & +0.66 & +0.76 & +0.70 & +0.70 \\
I.9.18 & 14--40 & +0.38 & +0.71 & +0.49 & +0.68 \\
Friedman \#1 & 9--40 & +0.44 & +0.76 & +0.21 & +0.74 \\
Sinc & 6--40 & $-$0.08 & $-$0.16 & $-$0.16 & $-$0.09 \\
Ackley & 6--38 & +0.56 & +0.46 & +0.59 & +0.25 \\
\bottomrule
\end{tabular*}
\caption{Reader study per law (Section~\ref{sec:reader}): range of live edge counts across its 12 networks, and Spearman correlations between reader performance and each index, fidelity, and separability.}
\label{tab:readerlaw}
\end{table}

\end{document}